\documentclass[10pt,twocolumn,letterpaper]{article}
\usepackage[pagenumbers]{cvpr}

\usepackage{array,longtable,tabularx}
\usepackage{colortbl}
\usepackage{stfloats}
\usepackage{float}
\usepackage[no-math]{fontspec}
\usepackage{xeCJK}
\setCJKsansfont{FandolHei-Regular.otf}
\setCJKmonofont{FandolFang-Regular.otf}
\definecolor{cvprblue}{rgb}{0.21,0.49,0.74}
\usepackage[pagebackref,breaklinks,colorlinks,allcolors=cvprblue]{hyperref}

\def\confName{CVPR}
\def\confYear{2027}
\definecolor{pendingblue}{RGB}{32,80,130}
\definecolor{pendinggreen}{RGB}{25,125,65}
\definecolor{tablerankfirst}{RGB}{158,209,146}
\definecolor{tableranksecond}{RGB}{209,235,202}
\definecolor{tablerankthird}{RGB}{232,239,177}
\newcommand{\tableranklegend}{%
  {\setlength{\fboxsep}{1pt}%
   \colorbox{tablerankfirst}{\strut 1}\,%
   \colorbox{tableranksecond}{\strut 2}\,%
   \colorbox{tablerankthird}{\strut 3}}}
\newcommand{\topichead}[1]{\par\noindent\textbf{#1.}\enspace\ignorespaces}
\newcommand{\ind}{\mathbf{1}}

\hypersetup{pdftitle={Beyond Character Accuracy: Rewarding Complete Text in Infographic Image Generation},pdfauthor={Anonymous Authors}}
\title{Beyond Character Accuracy:\\Rewarding Complete Text in Infographic Image Generation}
\author{%
  Zhaoran Zhao$^{*}$ \quad Bing Ma$^{*}$ \quad Yingjie Yin$^{\dagger}$ \quad Shihao Wang \quad Chenguang Ma\\[0.3em]
  Ant Group\\[0.3em]
  {\small\ttfamily\{zhaozhaoran.zzr,mabing.mb,gaoshi.yyj,shihao.wsh,chenguang.mcg\}@antgroup.com}\\[0.3em]
  {\small $^{*}$Equal contribution. \quad $^{\dagger}$Corresponding author.}}
\date{}
\hypersetup{pdfauthor={Zhaoran Zhao, Bing Ma, Yingjie Yin, Shihao Wang, Chenguang Ma}}

\usepackage[most]{tcolorbox}
\newtcolorbox{promptbox}[1]{breakable,enhanced,colback=gray!7,colframe=gray!45,boxrule=0.4pt,arc=2pt,left=7pt,right=7pt,top=5pt,bottom=5pt,fonttitle=\bfseries\small,coltitle=black,colbacktitle=gray!18,title={#1}}

\newcommand{\mainref}[1]{\ref{#1}}
\begin{document}
\begingroup
\setlength{\floatsep}{8pt plus 2pt minus 2pt}
\setlength{\textfloatsep}{10pt plus 2pt minus 2pt}
\setlength{\intextsep}{8pt plus 2pt minus 2pt}
\setlength{\dblfloatsep}{9pt plus 2pt minus 2pt}
\setlength{\dbltextfloatsep}{10pt plus 2pt minus 2pt}
\makeatletter\c@dbltopnumber=6\relax\makeatother
\twocolumn[{%
  \renewcommand\twocolumn[1][]{#1}%
  \maketitle
}]
\setlength{\abovedisplayskip}{5pt plus 2pt minus 1pt}
\setlength{\belowdisplayskip}{5pt plus 2pt minus 1pt}
\setlength{\abovedisplayshortskip}{2pt plus 1pt}
\setlength{\belowdisplayshortskip}{4pt plus 1pt minus 1pt}
\begin{abstract}Reliable infographic generation requires each requested text item to be rendered exactly as specified, with the correct number of occurrences and no extra text. Yet high character-level scores can conceal failures to meet these requirements in individual images. We propose \textbf{TextFulfill}, a post-training reward that combines character-level accuracy, exact text-item completion with equal weight per item, and image-level text compliance. It prioritizes fully compliant outputs while providing graded feedback for partial progress. We also introduce \textbf{InfoGraphBench}, which comprises 200 paired Chinese--English functional-page scenarios. Its evaluation protocol measures character-level matching (NCM-F1), exact text-item completion (NSEM), and image-level text compliance (NIEC) separately. We combine TextFulfill with style and palette rewards to post-train SenseNova-U1.5, yielding \textbf{InfoNet}, which raises the image-level text compliance rate on InfoGraphBench from 31.25\% to 37.50\% for Chinese prompts and from 22.50\% to 35.00\% for English prompts. InfoNet also achieves leading or competitive results on every reported metric across seven public text-rendering benchmarks, supporting the approach’s effectiveness in diverse text-rendering settings, including dense layouts and bilingual long text.
Controlled reward comparisons and ablations demonstrate the benefit of explicitly rewarding image-level text compliance, and experiments on additional generation backbones support the transferability of \textbf{TextFulfill}.
\end{abstract}
\par
\begin{figure}[!htbp]
\centering
\includegraphics[width=0.93\columnwidth]{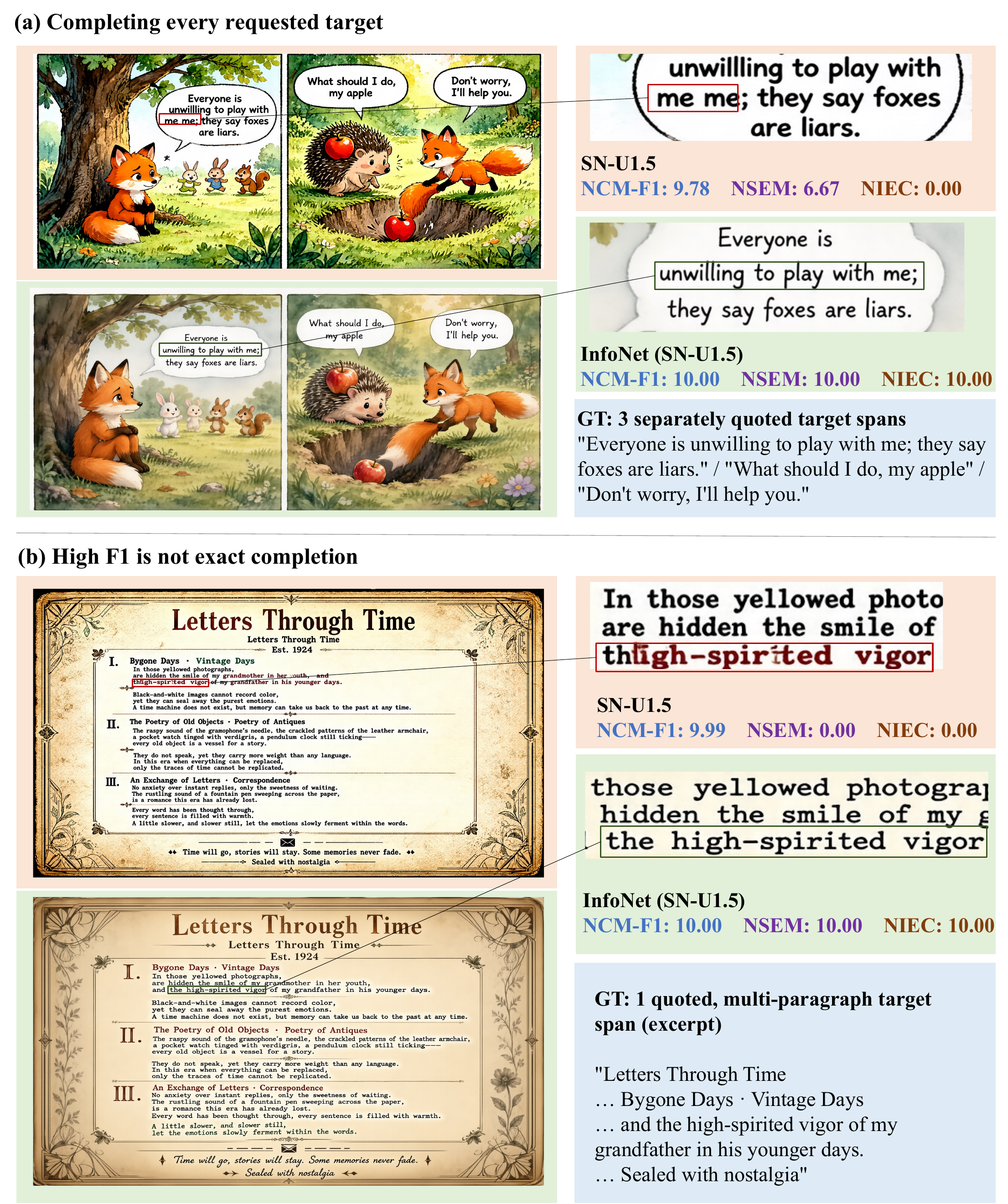}
\caption{Text errors despite high character coverage. Each pair shares a prompt and seed. (a) SN-U1.5 repeats “me” and matches only two of the three displayed targets (NSEM 6.67). (b) A malformed phrase breaks the single long target despite an NCM-F1 of 9.99. Scores use the two displayed comic frames in (a) and the full images in (b). Blue boxes show the targets or an excerpt.}
\label{fig:teaser}
\end{figure}

\section{Introduction}

Infographics communicate complex information by organizing text and illustrations into a compact visual hierarchy that helps readers navigate dense content \citep{peng2025bizgen,tang2026igenbench}. We focus on information-rich images such as service guides, tutorials, and informational posters, where short labels, detailed instructions, and reminders share a single page.

Advances in glyph conditioning, layout planning, and character-aware representations have made visual text generation increasingly accurate \citep{chen2023textdiffuser,chen2024textdiffuser2,liu2024glyphbyt5,tuo2024anytext}. Yet high average character accuracy does not ensure that every requested text item is complete. Figure \ref{fig:teaser} illustrates this gap: nearly correct text outputs remain noncompliant because of an unintended word repetition in dialogue and a malformed phrase in a long passage, despite NCM-F1 scores of 9.78 and 9.99, respectively. These examples motivate \emph{image-level text compliance}, which requires every requested text item to be rendered exactly, with the required number of occurrences and no extra text.

Optimizing for image-level text compliance requires training feedback that rewards both partial progress and complete success. Text-similarity and glyph-quality rewards provide useful feedback on rendered text \citep{tai2025textcrafter,zhu2026textpecker}, but the gains they produce need not translate into more fully compliant images. Character-level averages let long text items dominate shorter ones, while text-item-level averages overlook whether all requested text items are rendered correctly within a single image. A binary reward for image-level text compliance, however, cannot distinguish candidates when none fully complies. An effective training objective must therefore recognize complete delivery while retaining feedback on partial progress.

We propose TextFulfill, a post-training reward that explicitly prioritizes complete delivery while retaining graded feedback for incomplete text outputs. It combines character-level partial credit, equally weighted text-item completion, and a reward for completing all requested text items without extra text. Under the optical character recognition (OCR) and matching rules used during training, this text reward ranks every fully compliant candidate above every noncompliant one. When no candidate fully complies, character- and text-item-level feedback still distinguishes partial progress.

We introduce InfoGraphBench to evaluate the distinction between partial accuracy and complete delivery. It comprises 200 paired Chinese--English functional-page scenarios with explicit lists of requested text items that preserve repeated occurrences. Its protocol measures character coverage (NCM-F1), exact text-item completion (NSEM), and image-level text compliance (NIEC), supplemented by VLM-based instruction-following and image-quality scores, together with glyph structural fidelity (GSF) \citep{zhu2026textpecker}. These dimensions complement existing evaluations of text-rich rendering and infographic semantics \citep{liu2026ultratext,mao2026textatlas,xiang2026glyphanchor,zhao2025lexart,tang2026igenbench}.

Combining TextFulfill with reference-based style and palette rewards, we post-train SenseNova-U1.5 (SN-U1.5) \citep{diao2026sensenova} using DGPO \citep{luo2026dgpo} to obtain InfoNet. Against six publicly available image-generation baselines, InfoNet leads 11 of the 12 language-specific evaluation dimensions on InfoGraphBench. Relative to SN-U1.5, NSEM improves by 0.89\% in Chinese and 3.90\% in English, while NIEC improves by 20.0\% and 55.6\%, respectively. Across seven public text-rendering benchmarks, InfoNet leads on all reported metrics except the TIIF short-prompt score. Our contributions are:

\begin{itemize}
\item \textbf{TextFulfill}, a post-training reward that combines character-level partial credit, equally weighted text-item completion, and image-level text compliance to prioritize complete delivery while providing graded feedback for incomplete outputs.
\item \textbf{InfoGraphBench}, a benchmark of 200 paired Chinese--English functional-page scenarios with an occurrence-preserving protocol that distinguishes character coverage, exact text-item completion, and image-level text compliance, exposing delivery failures obscured by high character scores.
\item \textbf{InfoNet}, a post-trained image generator with leading results on InfoGraphBench and seven public text-rendering benchmarks. Experiments across generation backbones support the applicability of TextFulfill, while controlled reward comparisons and ablations demonstrate the contribution of its design to image-level text compliance.
\end{itemize}

\section{Related Work}

Recent general-purpose image generation models have expanded the capacity to generate text alongside visual content~\citep{diao2026sensenova,qwen2026image21,liu2026ernieimage,mosi2026mossimage,bfl2026flux3klein}. Specialized approaches improve text rendering through glyph and layout conditioning and character-aware encoders~\citep{chen2023textdiffuser,chen2024textdiffuser2,liu2024glyphbyt5,liu2024glyphbyt5v2,tuo2024anytext2,tuo2024anytext,yang2023glyphcontrol}. UniGlyph uses text masks and regional supervision, and GlyphAnchor introduces position-anchored glyph priors~\citep{wang2025uniglyph,xiang2026glyphanchor}. BizGen, PosterMaker, and PosterCraft bring region-aware generation, specialized text representations, and preference optimization to structured pages and posters~\citep{chen2025postercraft,gao2025postermaker,peng2025bizgen}.

Reward and preference optimization refine pretrained generators~\citep{black2024ddpo,liu2025flowgrpo,luo2026dgpo,wallace2024diffusiondpo}. POCA uses Pareto selection and a curriculum to coordinate visual-text rewards~\citep{fan2026poca}. For text similarity, TextCrafter selects the closest OCR substring independently for each target, combining mean and bottleneck scores with an excessive-output penalty~\citep{tai2025textcrafter}. For glyph quality, TextPecker combines structural anomaly assessment with semantic matching to guide post-training~\citep{zhu2026textpecker}. TextVerifier, TextAlign, and GlyphPrinter use character verification, hierarchical defect judgments, and regional glyph preferences~\citep{chen2026textverifier,cui2026textalign,shuai2026glyphprinter}.

TextDART/SCANNER handles split and merged detections, pooling coverage within shared target groups and assigning regional advantages~\citep{hu2026textdart}. IDSpect gives globally unique credit to target structural tokens~\citep{xie2026idspect}. TextFulfill assigns disjoint combinations of OCR units to individual target occurrences, including repeats, and rewards exact completion of all targets without extra text.

Public benchmarks assess text recognition and instruction following (OneIG and TIIF~\citep{chang2025oneig,wei2026tiif}), text regions and appearance (CVTG-2K and LeX~\citep{tai2025textcrafter,zhao2025lexart}), long text (LongText and STRICT~\citep{xomni2025longtext,zhang2025strict}), and text in dense layouts or bilingual scenes (TextAtlasEval and UltraText~\citep{mao2026textatlas,liu2026ultratext}). BizEval supplies compatible models with region layouts for article-level infographics and slides~\citep{peng2025bizgen}. IGenBench checks semantic consistency and data encoding under an all-correct criterion~\citep{tang2026igenbench}. PosterIQ evaluates joint satisfaction of poster-generation checkpoints~\citep{feng2026posteriq}. InfoTextBench reports phrase hit rates from explicit target lists for bilingual generation and editing~\citep{xiang2026glyphanchor}. Complementing these benchmarks, InfoGraphBench evaluates requested text at the character, text-item, and whole-image levels.

\section{Method}
\label{sec:method}

TextFulfill builds character, target, and image feedback on one exclusive assignment of OCR evidence to requested instances (Figure \ref{fig:pipeline}). The following subsections detail the matching procedure and reward design.

\begin{figure*}[!t]
\centering
\includegraphics[width=\textwidth]{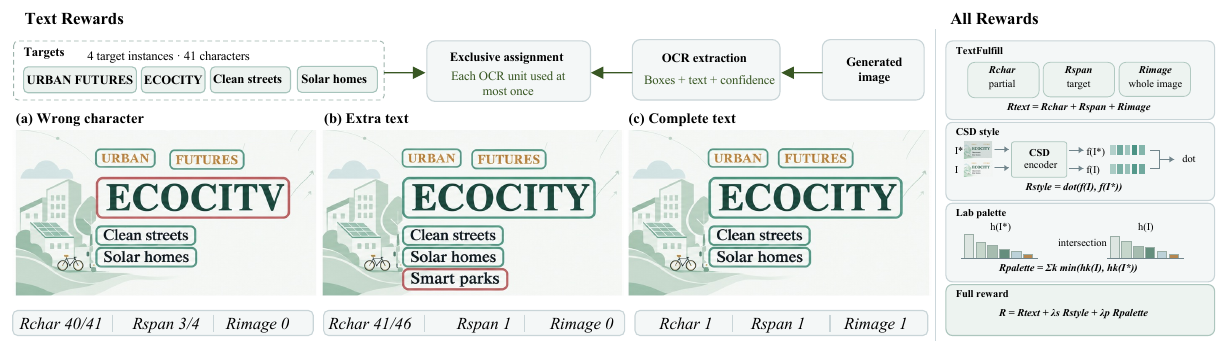}
\caption{TextFulfill and the full training reward. OCR extracts text and bounding boxes from each generated image; exclusive matching to the requested targets provides a shared correspondence for the three text rewards. The values beneath each candidate report $R_{\mathrm{char}}$, $R_{\mathrm{span}}$, and $R_{\mathrm{image}}$, each in $[0,1]$. (a) A character substitution reduces character credit and target completion. (b) Extra text reduces character accuracy and prevents image completion despite exact target completion. (c) Exact text without extras receives all three text rewards of 1. Auxiliary style and palette rewards compare normalized CSD features and Lab color distributions with a reference; these terms are combined with TextFulfill to form the full reward.}
\label{fig:pipeline}
\end{figure*}

\subsection{Problem Setup}
\label{sec:setup}

Given a prompt $p$ and an annotated list $T=(t_1,\ldots,t_B)$ of ground-truth (GT) text spans, the generator $G_\theta$ produces an image $I$. Here $B\ge1$ counts spans nonempty after normalization; repeated requests remain separate instances. PP-OCRv6~\citep{zhang2026ppocrv6} extracts OCR units $\mathcal{U}=\{u_k\}$ with text, confidence $c_k$, and boxes whose boundaries may differ from GT spans. Training and evaluation use the same fixed OCR models and text normalization $\nu$, including NFKC and casefolding. We write $a_b=\nu(t_b)$. For training, units with $c_k\ge0.5$ may match targets; all recognized nonempty text contributes to character counts and excess-text penalties.

\subsection{Instance-Preserving Correspondence}
\label{sec:align}

\topichead{Assignment constraints} Let $S_b$ denote the OCR units assigned to target $t_b$, with $S_b\cap S_{b'}=\varnothing$ for $b\neq b'$. Spatially compatible units are concatenated in local reading order into $\hat t_b$, with $\hat a_b=\nu(\hat t_b)$; unmatched targets have $S_b=\varnothing$ and an empty prediction. Rightward and downward neighbors are linked by box-overlap and distance thresholds. A merged box may be split only when its \emph{entire} normalized text decomposes exactly into complete known targets. Unused units contribute to excess-text penalties.

\topichead{Training-time matching} The training solver seeks to maximize $\sum_b m_b$, with per-target character credit $m_b$ defined in Eq.~\ref{eq:edit-credit}. Exact-target count and edit similarity break ties. The solver initializes a one-to-one Hungarian assignment~\citep{kuhn1955hungarian} over individual OCR units, then refines it by bounded combination search over spatially compatible sets. This approximate search supplies the shared correspondence for all three rewards below.

\subsection{Dense-to-Strict Completion Reward}
\label{sec:reward}

\topichead{Character accuracy} Let $d_b$ be the unit-cost Levenshtein distance~\citep{levenshtein1966binary} between $a_b$ and $\hat a_b$. Define the order-sensitive character credit as
\begin{equation}
m_b=\max(|a_b|,|\hat a_b|)-d_b .
\label{eq:edit-credit}
\end{equation}

This nonnegative credit is zero for an empty prediction and, unlike longest common subsequence credit, penalizes paired insertions and deletions. Let $N_T=\sum_b|a_b|$ and let $N_O$ count normalized characters in \emph{all} OCR units. Then
\begin{equation}
R_{\mathrm{char}}=\frac{2\sum_bm_b}{N_T+N_O}.
\label{eq:char}
\end{equation}

Unassigned and low-confidence characters count toward $N_O$ without adding credit.

\topichead{Target completion} The target completion reward $R_{\mathrm{span}}$ gives each requested instance equal weight so that short labels count as much as long targets.
\begin{equation}
R_{\mathrm{span}}=\frac{1}{B}\sum_{b=1}^{B}\mathbf{1}[a_b=\hat a_b].
\label{eq:span}
\end{equation}

\topichead{Image compliance} The image compliance reward $R_{\mathrm{image}}$ checks whether each image delivers all requested text, because high average target completion can coexist with residual errors across all images. The reward is 1 only when every target matches exactly and every nonempty OCR unit is assigned.
\begin{equation}
R_{\mathrm{image}}=\mathbf{1}\!\left[\bigwedge_{b=1}^{B}(a_b=\hat a_b)\;\land\;U_{\mathrm{extra}}=0\right],
\label{eq:image}
\end{equation}
where $U_{\mathrm{extra}}$ counts unused nonempty units. The three terms have equal weights:
\begin{equation}
R_{\mathrm{text}}=R_{\mathrm{char}}+R_{\mathrm{span}}+R_{\mathrm{image}}.
\label{eq:text_reward}
\end{equation}

\subsection{Full Training Objective}
\label{sec:post}

Two auxiliary rewards encourage similarity to a training reference $I^\star$ in style and color distribution. Let $f$ denote normalized CSD descriptors~\citep{somepalli2024style} and $h$ denote normalized Lab histograms. The palette reward uses histogram intersection~\citep{swain1991color}:
\begin{align}
R_{\mathrm{style}}&=\langle f(I),f(I^\star)\rangle,
\label{eq:style}\\
R_{\mathrm{palette}}&=\sum_k\min\{h_k(I),h_k(I^\star)\},
\label{eq:palette}
\end{align}
where $k$ indexes the normalized Lab histogram bins.
The full objective is
\begin{equation}
R=R_{\mathrm{text}}+\lambda_sR_{\mathrm{style}}+\lambda_pR_{\mathrm{palette}}.
\label{eq:full}
\end{equation}

Under the training OCR and matching rules, any candidate assigned $R_{\mathrm{image}}=1$ receives a strictly higher full reward $R$ than any candidate assigned $R_{\mathrm{image}}=0$, provided that the nonnegative weights satisfy $2\lambda_s+\lambda_p<1$ (see the appendix for the derivation).

\section{InfoGraphBench}
\label{sec:evaluation}
\topichead{Paired bilingual test set}
InfoGraphBench contains 400 test prompts instantiating 200 paired Chinese--English functional-page scenarios, with one prompt per language. The scenarios span three top-level families---structured infographics (80), procedural service guides (30), and general visual text designs (90)---and 28 secondary categories. Each case specifies a prompt, an output size, and a target-text list extracted from paired quotation marks, preserving order and repeated occurrences. The English prompts translate the same scenarios while preserving category labels and output dimensions. Their target lists are independently extracted from the translated prompts.

\topichead{Text organization}
Table~\ref{tab:infograph_organization} summarizes the three capability-oriented families. Structured infographics organize a complete topic into dense modules; procedural guides emphasize actionable steps for real-world services; and general visual text designs test requested text across diverse visual carriers and layouts. Service guides contain fewer characters but more target entries than general visual text designs, showing why character count alone does not describe item-level delivery requirements. Detailed category composition and text-length distributions are provided in the appendix.

\begin{table}[htbp]
\centering\footnotesize
\setlength{\tabcolsep}{3pt}
\renewcommand{\arraystretch}{1.1}
\caption{InfoGraphBench composition and text load. Text statistics use ZH-200.}\label{tab:infograph_organization}
\begin{tabular*}{\columnwidth}{@{\extracolsep{\fill}}lrrr@{}}\toprule
Scenario & \shortstack[r]{Prompts/\\language} & \shortstack[r]{Mean entries/\\prompt} & \shortstack[r]{Mean raw chars/\\prompt}\\\midrule
Structured infographics & 80 & 17.150 & 138.613\\
Procedural service guides & 30 & 22.633 & 115.867\\
General visual text design & 90 & 5.489 & 141.722\\
\bottomrule\end{tabular*}
\end{table}

\begin{table*}[!b]
\centering\footnotesize
\setlength{\tabcolsep}{2pt}
\renewcommand{\arraystretch}{1.02}
\caption{Text delivery and visual quality on InfoGraphBench (200 prompts per language).}\label{tab:main_infograph}
\begin{tabular*}{\linewidth}{@{\extracolsep{\fill}}lrrrrrrrrrrrr@{}}\toprule
 & \multicolumn{6}{c}{ZH-200} & \multicolumn{6}{c}{EN-200}\\
\cmidrule(lr){2-7}\cmidrule(lr){8-13}
Model & Following & Quality & NCM-F1 & NSEM & NIEC & GSF & Following & Quality & NCM-F1 & NSEM & NIEC & GSF\\\midrule
GPT-Image-2 & 9.777 & 9.984 & 8.910 & 8.580 & 1.650 & 9.815 & 9.572 & 9.959 & 9.290 & 8.253 & 1.000 & 9.973\\
Gemini 3 Pro Image & 9.611 & 9.965 & 9.464 & 8.809 & 3.200 & 9.909 & 9.445 & 9.927 & 9.490 & 8.256 & 2.800 & 9.956\\
\midrule
InfoNet (Ours) & \cellcolor{tablerankfirst}\textbf{9.626} & \cellcolor{tablerankfirst}\textbf{9.949} & \cellcolor{tablerankfirst}\textbf{9.659} & \cellcolor{tablerankfirst}\textbf{8.757} & \cellcolor{tablerankfirst}\textbf{3.750} & \cellcolor{tablerankfirst}\textbf{9.911} & \cellcolor{tablerankfirst}\textbf{9.495} & \cellcolor{tablerankfirst}\textbf{9.908} & \cellcolor{tableranksecond}9.493 & \cellcolor{tablerankfirst}\textbf{8.238} & \cellcolor{tablerankfirst}\textbf{3.500} & \cellcolor{tablerankfirst}\textbf{9.967}\\
SN-U1.5 & \cellcolor{tableranksecond}9.471 & 9.841 & \cellcolor{tableranksecond}9.634 & \cellcolor{tableranksecond}8.680 & \cellcolor{tablerankthird}3.125 & \cellcolor{tableranksecond}9.827 & \cellcolor{tableranksecond}9.354 & \cellcolor{tablerankthird}9.715 & \cellcolor{tablerankthird}9.457 & \cellcolor{tableranksecond}7.929 & \cellcolor{tableranksecond}2.250 & \cellcolor{tableranksecond}9.864\\
Qwen-Image-2.1 & \cellcolor{tablerankthird}9.425 & \cellcolor{tableranksecond}9.892 & \cellcolor{tablerankthird}9.471 & \cellcolor{tablerankthird}8.555 & \cellcolor{tableranksecond}3.137 & \cellcolor{tablerankthird}9.820 & \cellcolor{tablerankthird}9.278 & \cellcolor{tableranksecond}9.813 & 9.323 & \cellcolor{tablerankthird}7.606 & \cellcolor{tablerankthird}1.963 & 9.735\\
TextPecker & 6.889 & 9.023 & 8.331 & 5.759 & 0.450 & 9.443 & 6.118 & 8.643 & 8.583 & 4.747 & 0.150 & 9.697\\
ERNIE-Image & 7.855 & 8.612 & 8.468 & 6.992 & 0.975 & 9.082 & 7.605 & 8.250 & 8.599 & 5.207 & 0.125 & 9.264\\
MOSS-Image & 9.232 & \cellcolor{tablerankthird}9.852 & 9.384 & 8.114 & 2.175 & 9.778 & 9.086 & 9.709 & 6.926 & 4.871 & 0.550 & 9.674\\
FLUX.3 Klein Base & 9.048 & 9.737 & 7.512 & 3.034 & 0.037 & 6.850 & 9.156 & 9.542 & \cellcolor{tablerankfirst}\textbf{9.502} & 7.497 & 1.412 & \cellcolor{tablerankthird}9.842\\
\bottomrule\end{tabular*}
\par\smallskip\begin{minipage}{\linewidth}\footnotesize Scores are 0--10 (higher is better). NCM-F1 measures character coverage, NSEM exact target completion, NIEC image-level compliance, and GSF glyph structural fidelity. Mean NIEC divided by 10 gives the image pass rate. Shading marks the top three per column among InfoNet and the six public baselines \tableranklegend{}.\end{minipage}
\end{table*}

\topichead{Evaluation inputs}
\phantomsection\label{sec:metrics}%
We transcribe evaluation images with the same fixed PP-OCRv6 models used for the training reward~\citep{zhang2026ppocrv6}. The shared text normalization $\nu$ includes NFKC and casefolding. For image $i$, let $t_{ij}$ denote the raw text of its GT target $j$ and set $a_{ij}=\nu(t_{ij})$. The list $\mathcal{T}_i=(a_{i1},\ldots,a_{iK_i})$ contains the $K_i$ nonempty normalized GT target instances, with repetitions retained. Let $y_i$ be the normalized aggregate OCR transcript, and let $\mathcal{B}_i=(b_{i1},\ldots,b_{iL_i})$ contain the normalized nonempty transcripts of $L_i$ OCR boxes. Each $b_{i\ell}$ denotes the text in box $\ell$; its coordinates are retained separately for alignment. We evaluate three complementary levels.

\topichead{Character coverage (NCM-F1)}
NCM-F1 measures character coverage by matching Normalized Character Multisets (NCM). Let $g_i(c)=\sum_j\operatorname{count}_c(a_{ij})$ and $o_i(c)=\operatorname{count}_c(y_i)$. With $G_i=\sum_j|a_{ij}|$, $P_i=|y_i|$, and $M_i=\sum_c\min\{g_i(c),o_i(c)\}$,
\begin{equation}
\begin{aligned}
\text{NCM-R}_i&=\frac{10M_i}{G_i},\quad
\text{NCM-P}_i=\frac{10M_i}{P_i},\\
\text{NCM-F1}_i&=\frac{20M_i}{G_i+P_i}.
\end{aligned}
\label{eq:ncm_eval}
\end{equation}

When $P_i=0$ (and $G_i>0$ by construction), all three scores are defined as zero. NCM measures character coverage independently of alignment and ignores character order and target boundaries.

\topichead{Exact target completion (NSEM)}
For item-level metrics, we formulate a geometry-aware global exact-cover problem over the character positions in $\mathcal{B}_i$. A target may use at most one contiguous run from each box and may join runs across boxes only when their geometry admits a consistent reading order. Each OCR character position can be used at most once. The binary optimization lexicographically maximizes the number of completed target instances, then their character count, and finally minimizes cross-box joins. Let $z_{ij}\in\{0,1\}$ indicate that target instance $a_{ij}$ is covered character for character. Normalized Span Exact Match (NSEM) weights every original target instance equally:
\begin{equation}
\mathrm{NSEM}_i=\frac{10}{K_i}\sum_{j=1}^{K_i}z_{ij}.
\label{eq:nsem_eval}
\end{equation}

An incomplete target contributes zero regardless of its length or fraction of correct characters. The resulting global exact-cover solution supplies the shared completion variables used by NSEM and NIEC.

\topichead{Strict image compliance (NIEC)}
Normalized Image Exact Compliance (NIEC) assigns 10 only when all targets are complete and no per-box OCR character remains unused. Let $Q_i=\sum_{\ell=1}^{L_i}|b_{i\ell}|$ and $U_i=Q_i-\sum_j z_{ij}|a_{ij}|$. Then
\begin{equation}
\mathrm{NIEC}_i=10\,\mathbf{1}\!\left[\sum_{j=1}^{K_i}z_{ij}=K_i\right]
\mathbf{1}[U_i=0].
\label{eq:niec_eval}
\end{equation}

For targets \texttt{AB} and \texttt{CD}, OCR outputs \texttt{BA} and \texttt{CD} yield NCM-F1 $=10$, NSEM $=5$, and NIEC $=0$; correct outputs plus two extra characters \texttt{XY} yield $8$, $10$, and $0$.

\topichead{Complementary metrics}
Beyond text delivery, we introduce VLM-based instruction-following and image-quality scores using Kimi-K3~\citep{moonshot2026kimik3}. These scores assess how well a generated image follows its prompt and its visual quality, respectively, each on a 0--10 scale. The system-prompt rubrics are detailed in the appendix. We also report glyph structural fidelity (GSF), a complementary text-related metric computed with the open TextPecker (InternVL3-8B) evaluator~\citep{zhu2026textpecker} to assess the structural integrity of rendered glyphs. Scores are linearly rescaled from the original paper's 0--1 range to 0--10.

\section{Experiments}
\begin{figure*}[!tb]
\centering
\includegraphics[page=2,width=0.94\textwidth,trim=5.5bp 0bp 1.5bp 0bp,clip]{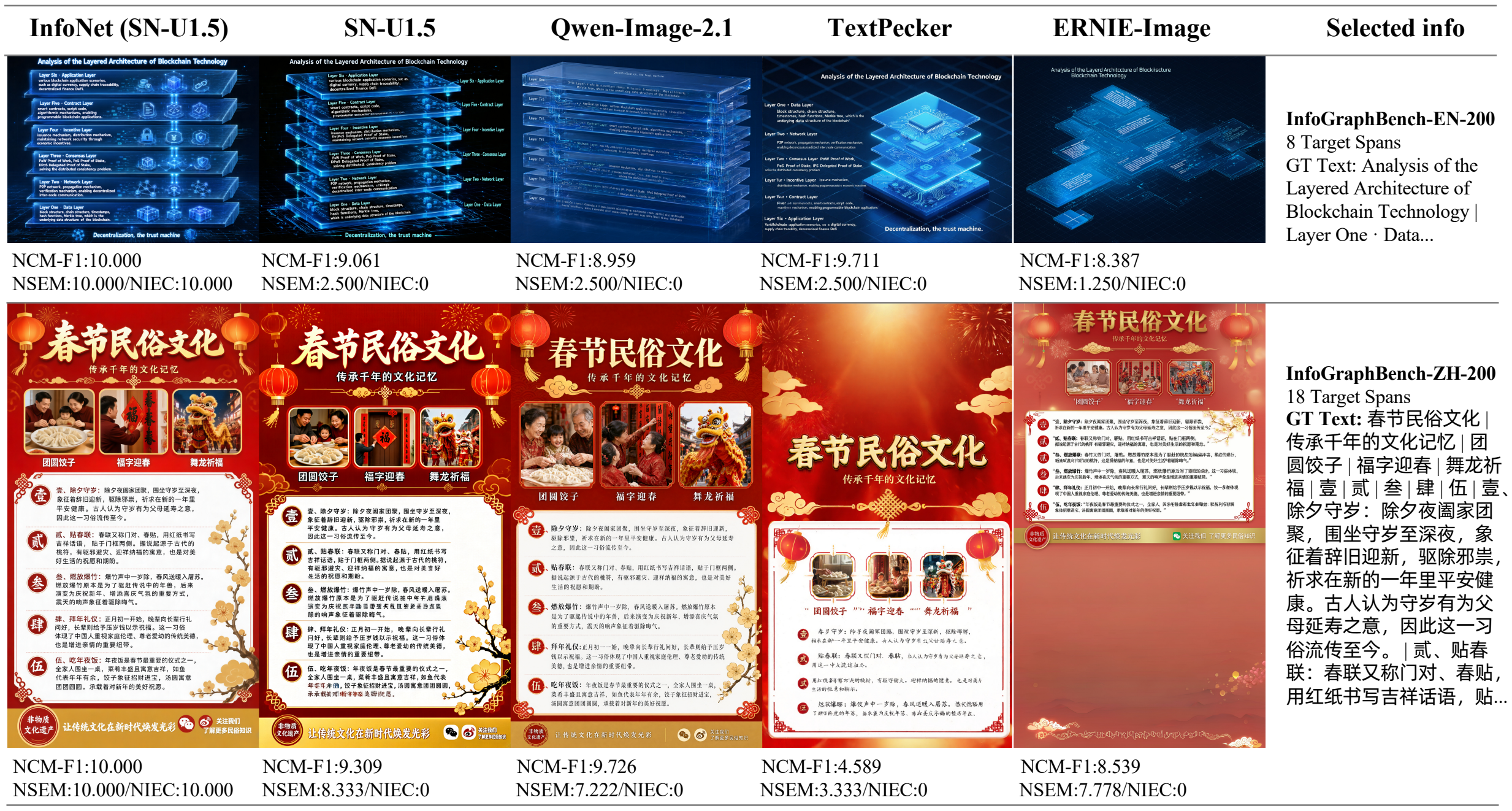}
\captionsetup{skip=6pt}
\caption{Text delivery on InfoGraphBench. Each row compares five models using the same prompt and seed. The right column gives the requested span count and target text excerpt. Scores use a 0--10 scale. Only InfoNet completes every target without extra OCR text in both examples (NIEC $=10$).}
\label{fig:qualitative_infograph}
\end{figure*}

\subsection{Experimental Setup}
\label{sec:train}

\topichead{Training data} We constructed 84,715 image--prompt pairs using materials from a commercial assistant for everyday services. The dataset covers infographics, posters, mobile service pages, and general graphic design. Target strings extracted from the prompts are used to compute the text rewards, and the paired images serve as references for the style and palette rewards. All reward and matching variants trained in this study use the same dataset. The appendix describes the data sources and construction process.

\topichead{Post-training} InfoNet starts from the official SN-U1.5 weights~\citep{diao2026sensenova} and uses DGPO~\citep{luo2026dgpo} with rank-32 LoRA~\citep{hu2022lora}. We set $\lambda_s=\lambda_p=0.05$ in Eq.~\ref{eq:full}, giving $2\lambda_s+\lambda_p=0.15<1$. Following DGPO, the group-normalized advantage is $A_i=(R_i-\bar R)/(\sigma_R+10^{-4})$, with group mean $\bar R$ and population standard deviation $\sigma_R$. The main post-training comparisons use final checkpoints at 5,200 steps. See the appendix for further training details.

\topichead{Evaluation} We compare InfoNet with six publicly available baselines (SN-U1.5, Qwen-Image-2.1, ERNIE-Image, MOSS-Image, FLUX.3 Klein Base, and TextPecker) on InfoGraphBench and seven public text-rendering benchmarks. GPT-Image-2 and Gemini 3 Pro Image serve as closed-source references on InfoGraphBench~\citep{openai2026gptimage2,google2025gemini3proimage}. The public benchmarks cover rendering multiple text items, dense layouts, and bilingual long text (Table~\ref{tab:main_public}). All models generate images using the original prompts and the same image sizes. For TextPecker, we use Qwen-Image with the authors’ officially released SQPA adapter~\citep{zhu2026sqpa}. For the main InfoGraphBench comparison, each of the six baselines and InfoNet generates 800 images per language using seeds 42--45. We average image scores within each language and weight the languages equally for bilingual results. Public benchmarks use official metrics or their reproduced counterparts.

\begin{figure*}[!tp]
\centering
\begin{minipage}{\linewidth}
\captionsetup{type=table}
\centering\footnotesize
\setlength{\tabcolsep}{1.5pt}
\renewcommand{\arraystretch}{1.03}
\caption{Text rendering on seven public benchmarks.}\label{tab:main_public}
\begin{tabular*}{\linewidth}{@{\extracolsep{\fill}}llccccccc@{}}\toprule
Benchmark / split & Metric & \textbf{InfoNet} & SN-U1.5 & Qwen-Image-2.1 & TextPecker & ERNIE-Image & MOSS-Image & FLUX.3 Klein Base\\\midrule
OneIG & EN TextScore $\uparrow$ & \cellcolor{tablerankfirst}\textbf{0.989} & \cellcolor{tableranksecond}0.983 & 0.959 & 0.974 & 0.870 & 0.888 & \cellcolor{tablerankthird}0.978\\
 & ZH TextScore $\uparrow$ & \cellcolor{tablerankfirst}\textbf{0.998} & \cellcolor{tableranksecond}0.990 & \cellcolor{tablerankthird}0.966 & 0.956 & 0.768 & 0.555 & 0.908\\
\addlinespace[0.75pt]
CVTG-2K & WordAcc $\uparrow$ & \cellcolor{tablerankfirst}\textbf{0.972} & \cellcolor{tableranksecond}0.965 & 0.866 & 0.913 & 0.867 & \cellcolor{tablerankthird}0.918 & 0.916\\
 & NED $\uparrow$ & \cellcolor{tablerankfirst}\textbf{0.984} & \cellcolor{tableranksecond}0.980 & 0.928 & 0.957 & 0.942 & 0.956 & \cellcolor{tablerankthird}0.958\\
\addlinespace[0.75pt]
TIIF & Short $1-\mathrm{GNED}$ $\uparrow$ & \cellcolor{tableranksecond}0.873 & \cellcolor{tablerankthird}0.860 & 0.759 & \cellcolor{tablerankfirst}\textbf{0.943} & 0.607 & 0.696 & 0.678\\
 & Long $1-\mathrm{GNED}$ $\uparrow$ & \cellcolor{tablerankfirst}\textbf{0.845} & 0.790 & 0.788 & \cellcolor{tablerankthird}0.821 & 0.706 & \cellcolor{tableranksecond}0.825 & 0.763\\
\addlinespace[0.75pt]
TextAtlasEval (overall) & F1 $\uparrow$ & \cellcolor{tablerankfirst}\textbf{0.893} & \cellcolor{tableranksecond}0.848 & 0.542 & \cellcolor{tablerankthird}0.691 & 0.591 & 0.601 & 0.658\\
 & CER $\downarrow$ & \cellcolor{tablerankfirst}\textbf{0.185} & \cellcolor{tableranksecond}0.202 & 0.450 & \cellcolor{tablerankthird}0.337 & 0.432 & 0.447 & 0.383\\
\addlinespace[0.75pt]
LeX & PNED $\downarrow$ & \cellcolor{tablerankfirst}\textbf{1.887} & \cellcolor{tablerankthird}2.307 & 3.619 & \cellcolor{tableranksecond}2.074 & 3.254 & 2.446 & 3.858\\
 & Recall $\uparrow$ & \cellcolor{tablerankfirst}\textbf{0.867} & 0.818 & \cellcolor{tableranksecond}0.836 & 0.809 & 0.740 & \cellcolor{tablerankthird}0.829 & 0.784\\
\midrule\multicolumn{9}{@{}l}{\textbf{Detailed text rendering results}}\\\addlinespace[1pt]
TextVisionBlend & F1 $\uparrow$ & \cellcolor{tablerankfirst}\textbf{0.862} & \cellcolor{tableranksecond}0.832 & 0.375 & 0.521 & 0.564 & \cellcolor{tablerankthird}0.594 & 0.434\\
\hspace{0.45em}{\scriptsize (TextAtlasEval subset)} & CER $\downarrow$ & \cellcolor{tablerankfirst}\textbf{0.240} & \cellcolor{tableranksecond}0.245 & 0.533 & 0.603 & 0.494 & \cellcolor{tablerankthird}0.429 & 0.677\\
\addlinespace[0.75pt]
UltraText & Composite $\uparrow$ & \cellcolor{tablerankfirst}\textbf{97.690} & \cellcolor{tablerankthird}77.490 & \cellcolor{tableranksecond}89.630 & 45.000 & 46.410 & 75.310 & 65.080\\
 & Fidelity $\uparrow$ & \cellcolor{tablerankfirst}\textbf{96.710} & \cellcolor{tablerankthird}76.270 & \cellcolor{tableranksecond}88.760 & 34.760 & 39.420 & 71.640 & 62.850\\
\addlinespace[0.75pt]
LongText & EN coverage $\uparrow$ & \cellcolor{tablerankfirst}\textbf{0.987} & \cellcolor{tableranksecond}0.980 & \cellcolor{tablerankthird}0.961 & 0.956 & 0.893 & 0.959 & 0.960\\
 & ZH coverage $\uparrow$ & \cellcolor{tablerankfirst}\textbf{0.991} & \cellcolor{tableranksecond}0.985 & 0.961 & \cellcolor{tablerankthird}0.970 & 0.885 & 0.735 & 0.844\\
\bottomrule\end{tabular*}
\par\smallskip\begin{minipage}{\linewidth}\footnotesize EN/ZH denote English/Chinese. Arrows show the preferred direction, shading marks row ranks \tableranklegend{}, and bold marks the best score. OneIG TextScore is a composite metric. WordAcc, NED, CER, and GNED denote word accuracy, normalized edit similarity, character error rate, and global normalized edit distance, respectively. TextAtlasEval (overall) averages four domains. UltraText scores range from 0 to 100. LongText measures word coverage in English and character coverage in Chinese. LeX PNED is a matching cost without global normalization.\end{minipage}

\end{minipage}\par\smallskip
\includegraphics[page=1,width=0.94\textwidth,trim=5.5bp 0bp 3.5bp 0bp,clip]{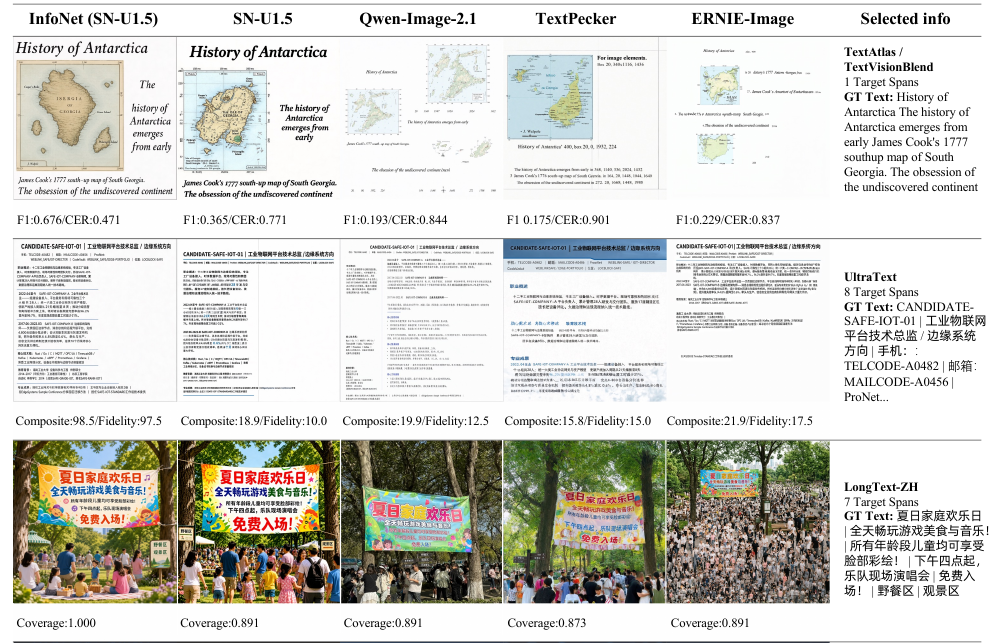}
\captionsetup{skip=6pt}
\caption{Text rendering on public benchmarks. From top to bottom, the rows show per-image F1/CER on TextVisionBlend, Composite/Fidelity on UltraText, and Chinese text coverage on LongText, using the metrics in the lower block of Table~\ref{tab:main_public}. Each row shares a prompt and seed. The right column shows requested text or excerpts.}
\label{fig:qualitative_public}
\end{figure*}

\subsection{Experiment Results}
\label{sec:experiment_results}

\topichead{Quantitative results on InfoGraphBench} Similar character coverage can yield very different rates of complete delivery (Table~\ref{tab:main_infograph}). On English prompts, FLUX.3 Klein Base has slightly higher NCM-F1 than InfoNet (9.502 vs.\ 9.493), yet only 14.1\% of its images pass the compliance check, compared with 35.0\% for InfoNet. Relative to its own base, SN-U1.5, InfoNet raises the image pass rate from 31.25\% to 37.50\% in Chinese and from 22.50\% to 35.00\% in English, while NCM-F1 moves by less than 0.04 points in either language. Following, Quality, and GSF also improve over the base in both languages.

\topichead{Qualitative results on InfoGraphBench} The examples in Figure~\ref{fig:qualitative_infograph} illustrate the distinction between character coverage and complete text delivery. For the displayed English blockchain image, TextPecker scores 9.711 on NCM-F1 but matches only two of eight requested spans exactly. For the displayed Chinese Spring Festival guide, SN-U1.5 matches 15 of 18 spans exactly. Both outputs fail the image-level test (NIEC $=0$). InfoNet matches all requested spans in both examples with no extra OCR text (NIEC $=10$).

\topichead{Quantitative results on public benchmarks} Table~\ref{tab:main_public} compares InfoNet with six baselines across seven public benchmarks. InfoNet leads on the reported metrics except for TIIF short prompts, where TextPecker leads. The lower block reports detailed results for text interleaved with imagery (TextVisionBlend~\citep{mao2026textatlas}), dense text across multiple regions (UltraText~\citep{liu2026ultratext}), and bilingual long text (LongText~\citep{xomni2025longtext}). InfoNet improves over SN-U1.5 on all six metrics. To test whether the gains extend beyond OCR-based scoring, we further examine UltraText's direct visual assessment. Unlike the PP-OCRv6 used during training, Q-Judger directly compares generated images with structured text references to assess text accuracy and completeness. InfoNet raises Text Fidelity from 76.27 to 96.71 (+20.44 points), showing that a visual evaluator not used to compute the training reward also detects improved text rendering. This provides complementary cross-evaluator evidence for the gains measured by OCR-based metrics.

\topichead{Qualitative results on public benchmarks} Figure~\ref{fig:qualitative_public} presents per-image comparisons on public benchmarks, with scores computed using the corresponding dataset metrics in Table~\ref{tab:main_public}. On TextVisionBlend, InfoNet preserves the map title and surrounding explanations, while TextPecker inserts box-coordinate annotations. In the UltraText résumé, InfoNet renders text across the contact, work history, and skills sections and scores 97.5 on Text Fidelity, compared with 10.0 for SN-U1.5. In LongText-ZH, InfoNet renders the event banner along with the smaller picnic- and viewing-area labels. Case selection and failure cases are described in the appendix.

\subsection{Ablation Studies}
\label{sec:ablation}

We compare reward components, appearance rewards, alternative rewards and matching rules, and backbone transfer (Table~\ref{tab:core_ablation}). Figures~\ref{fig:reward_components}--\ref{fig:cross_base} use matched prompts and seeds. Scores range from 0 to 10. Red boxes mark selected text errors, and GT Text lists the requested text.

\begin{figure}[!htbp]
\centering
\noindent\makebox[0.205\linewidth][c]{\scriptsize\bfseries \ref{exp:full} InfoNet}%
\makebox[0.205\linewidth][c]{\scriptsize \ref{exp:without-character} w/o $R_{\mathrm{char}}$}%
\makebox[0.205\linewidth][c]{\scriptsize \ref{exp:without-target} w/o $R_{\mathrm{span}}$}%
\makebox[0.205\linewidth][c]{\scriptsize \ref{exp:without-image} w/o $R_{\mathrm{image}}$}%
\makebox[0.18\linewidth][c]{\scriptsize\bfseries GT Text}\par
\vspace{2pt}
\includegraphics[width=\columnwidth,trim=43bp 72bp 39bp 109bp,clip]{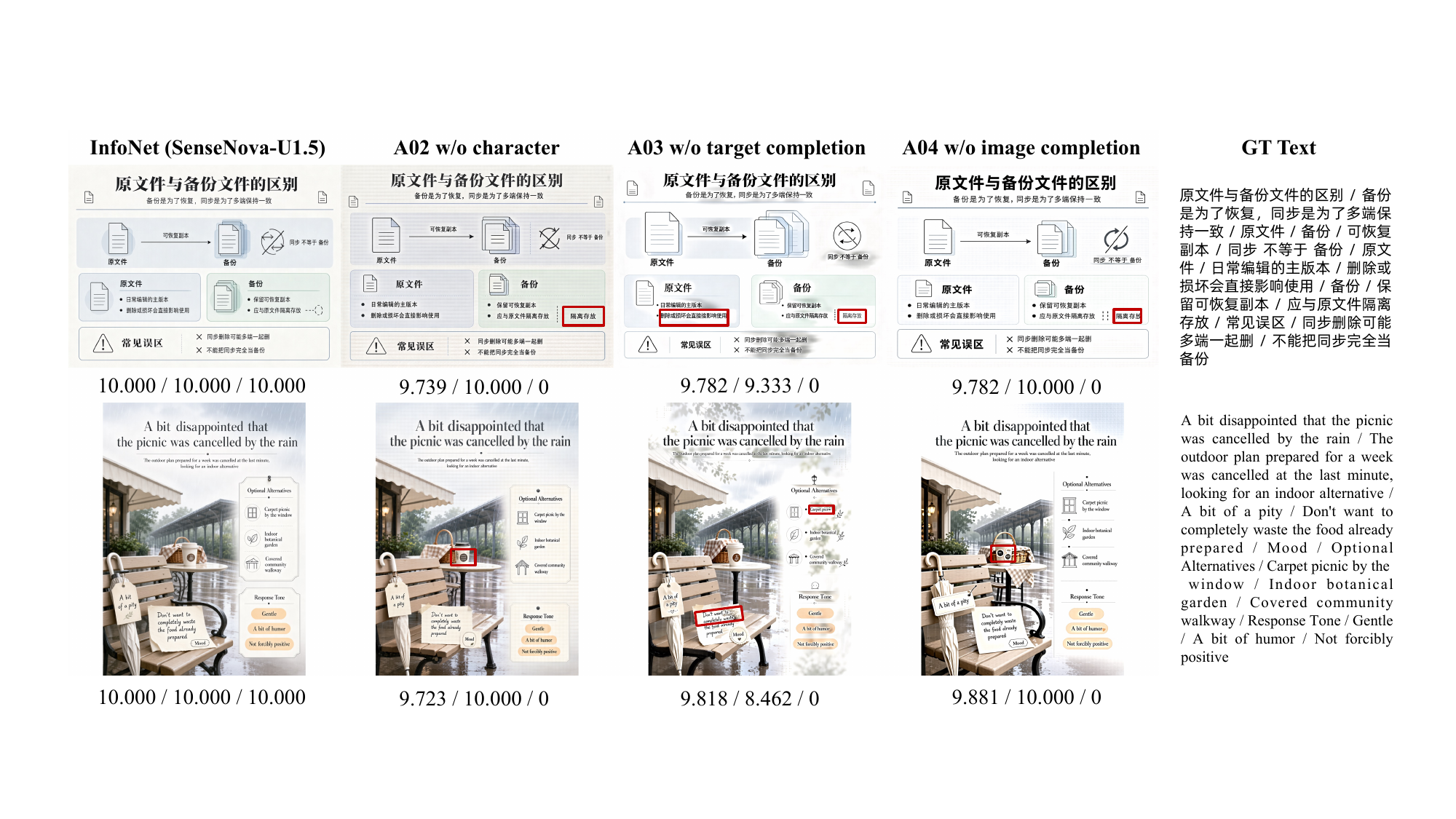}
\caption{Removing individual text rewards on SN-U1.5. \ref{exp:without-character} and \ref{exp:without-image} render all requested text but add extra text. \ref{exp:without-target} leaves some requested items incomplete. Scores are NCM-F1 / NSEM / NIEC.}
\label{fig:reward_components}
\end{figure}

\begin{figure}[!htbp]
\centering
\noindent\makebox[\linewidth][l]{\hspace*{0.1004\linewidth}%
\makebox[0pt][c]{\begin{minipage}[b]{0.20\linewidth}\centering\scriptsize\bfseries \ref{exp:full} InfoNet\\(full)\end{minipage}}%
\hspace*{0.2540\linewidth}%
\makebox[0pt][c]{\begin{minipage}[b]{0.20\linewidth}\centering\scriptsize\bfseries \ref{exp:text-only} TextFulfill\\(text only)\end{minipage}}%
\hspace*{0.2761\linewidth}%
\makebox[0pt][c]{\begin{minipage}[b]{0.20\linewidth}\centering\scriptsize\bfseries \ref{exp:full} InfoNet\\(full)\end{minipage}}%
\hspace*{0.2537\linewidth}%
\makebox[0pt][c]{\begin{minipage}[b]{0.20\linewidth}\centering\scriptsize\bfseries \ref{exp:text-only} TextFulfill\\(text only)\end{minipage}}%
}\par
\vspace{2pt}
\includegraphics[width=\columnwidth,trim=79.5bp 131bp 68.5bp 177bp,clip]{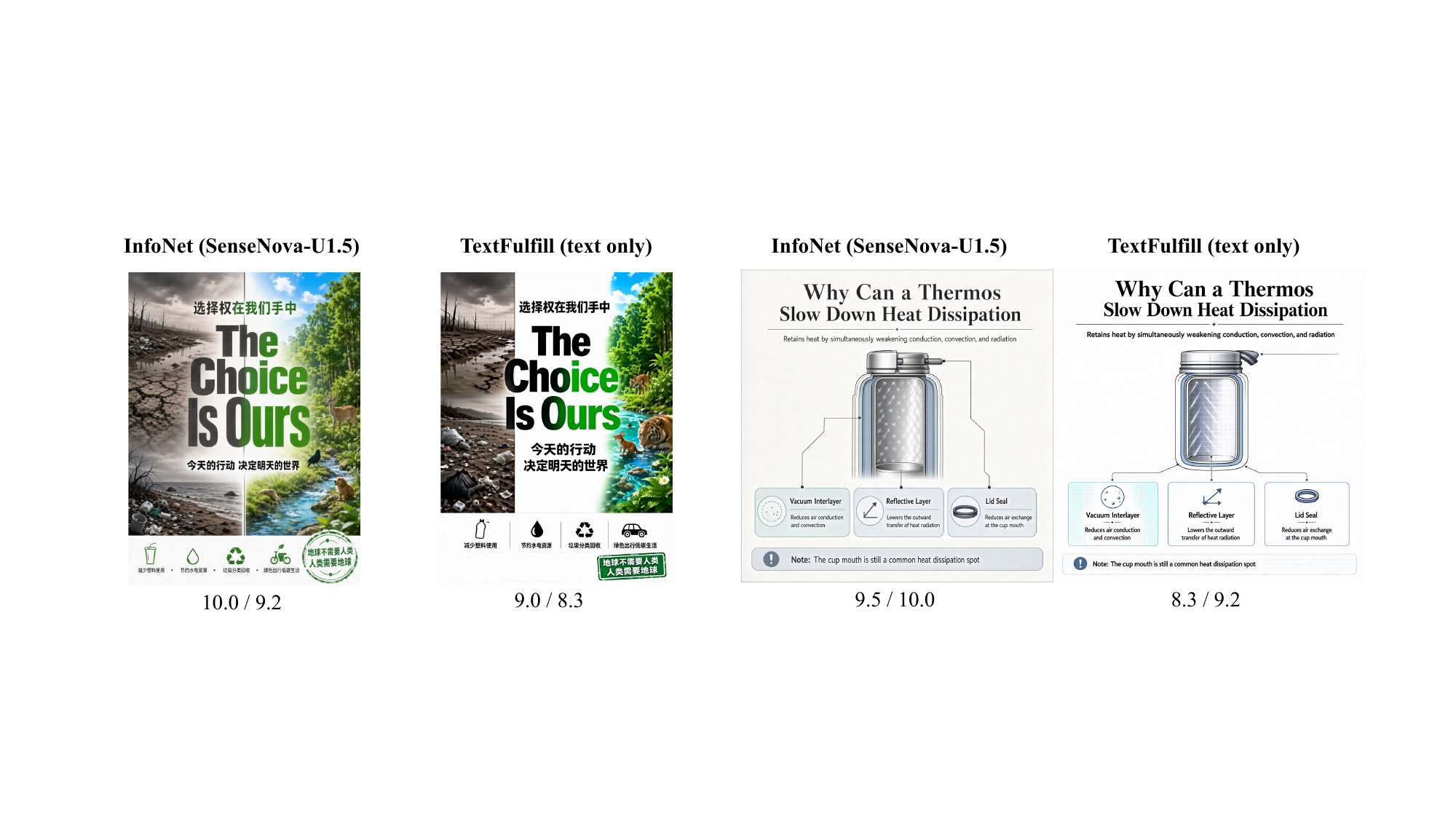}
\caption{Adding style and palette rewards improves instruction following and image quality on both the poster and the thermos diagram, as rated by Kimi-K3.}
\label{fig:tradeoff}
\end{figure}

\begin{figure}[!htbp]
\centering
{\scriptsize
\vbox{\offinterlineskip
  \hbox{%
    \makebox[0.197\linewidth]{\strut\ref{exp:full}}%
    \makebox[0.197\linewidth]{\ref{exp:whole-image-edit}}%
    \makebox[0.197\linewidth]{\ref{exp:hungarian}}%
    \makebox[0.197\linewidth]{\ref{exp:textpecker}}}%
  \hbox{\bfseries
    \makebox[0.197\linewidth]{\strut InfoNet}%
    \makebox[0.197\linewidth]{Whole-image}%
    \makebox[0.197\linewidth]{Hungarian}%
    \makebox[0.197\linewidth]{TextPecker}%
    \makebox[0.212\linewidth]{GT Text}}%
  \hbox{\bfseries
    \makebox[0.197\linewidth]{\strut(full)}%
    \makebox[0.197\linewidth]{edit distance}%
    \makebox[0.197\linewidth]{matching}%
    \makebox[0.197\linewidth]{reward}}%
}}\par
\vspace{2pt}
\includegraphics[width=\columnwidth,trim=33.5bp 78.5bp 12.5bp 101bp,clip]{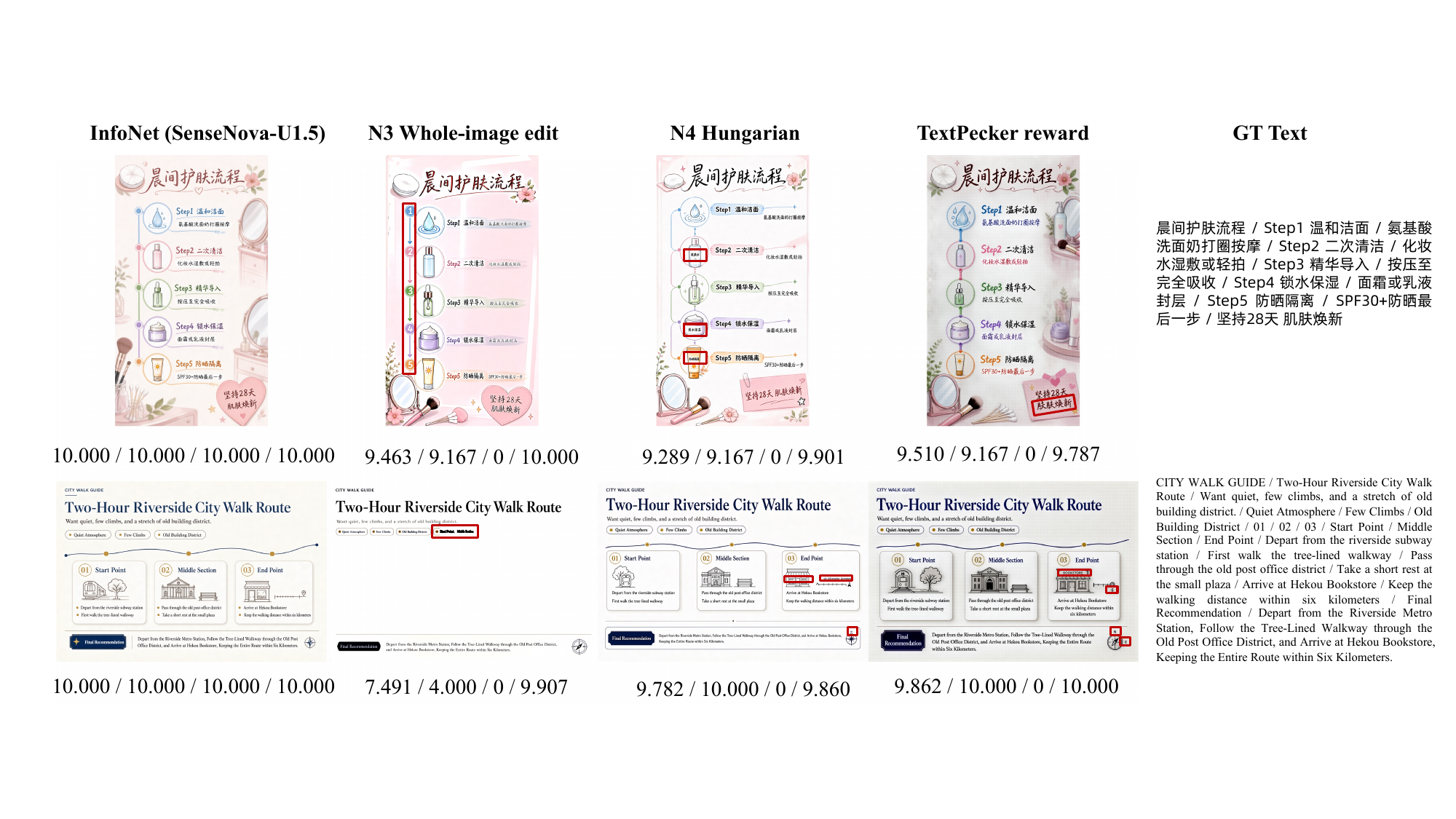}
\caption{Comparing text rewards and matching rules with the same backbone and appearance rewards. Only InfoNet renders all requested text with no extra text detected by OCR in both examples. Scores are NCM-F1 / NSEM / NIEC / GSF.}
\label{fig:reward_design}
\end{figure}

\begin{figure}[!htbp]
\centering
{\scriptsize
\vbox{\offinterlineskip
  \hbox{\bfseries
    \makebox[0.386\linewidth]{\strut SN-U1.5}%
    \makebox[0.386\linewidth]{ERNIE-Image}%
    \makebox[0.228\linewidth]{GT Text}}%
  \vskip 1pt
  \hbox{\color{black!35}%
    \makebox[0.386\linewidth]{\rule{0.362\linewidth}{0.4pt}}%
    \makebox[0.386\linewidth]{\rule{0.362\linewidth}{0.4pt}}%
    \makebox[0.228\linewidth]{\rule{0.204\linewidth}{0.4pt}}}%
  \vskip 1pt
  \hbox{%
    \makebox[0.193\linewidth]{\strut Post-trained}%
    \makebox[0.193\linewidth]{Original}%
    \makebox[0.193\linewidth]{Post-trained}%
    \makebox[0.193\linewidth]{Original}}%
}}\par
\vspace{3pt}
\includegraphics[width=\columnwidth,trim=22.5bp 165.5bp 19.5bp 133bp,clip]{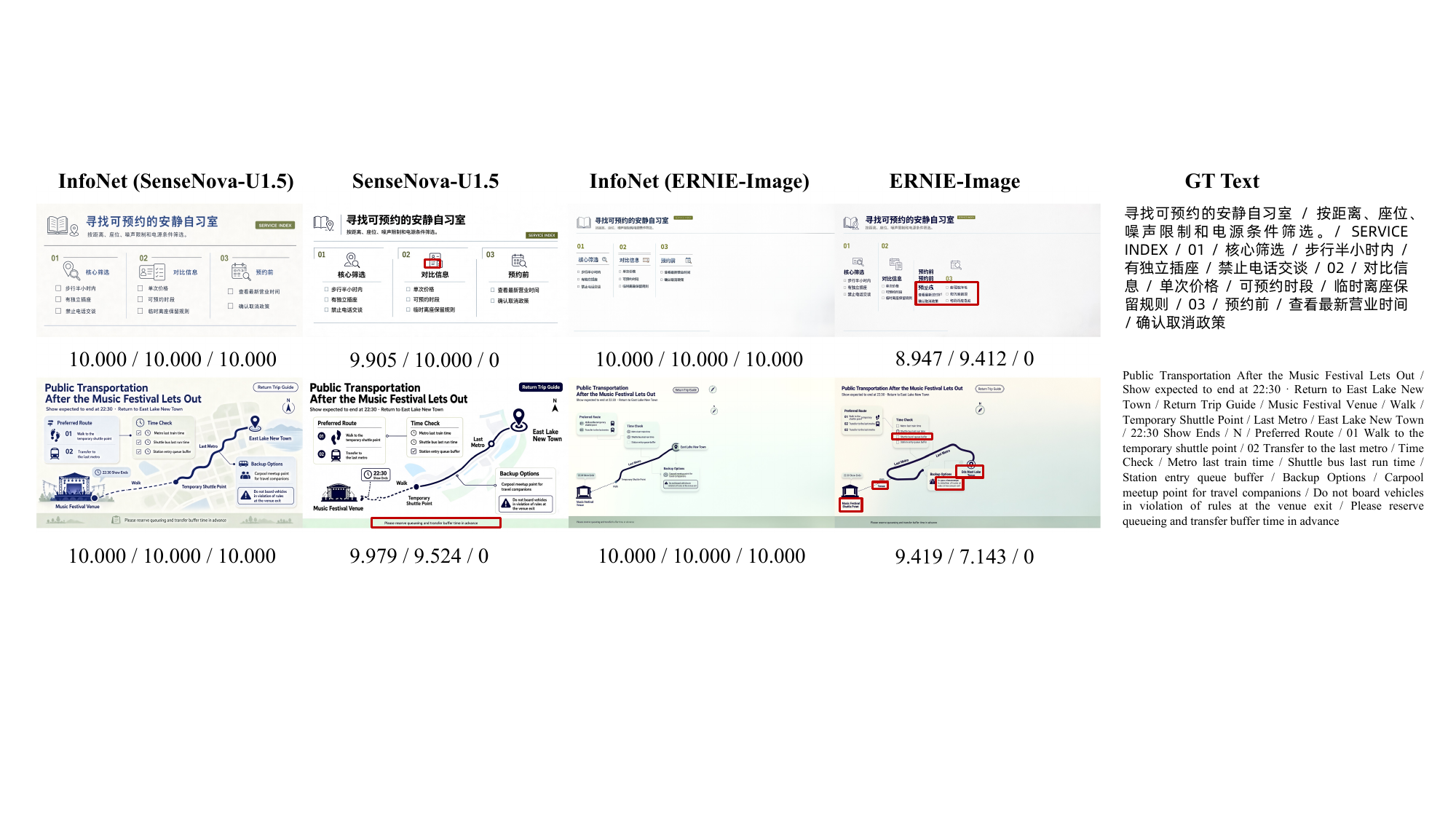}
\par
\caption{The full reward improves text delivery on SN-U1.5 and ERNIE-Image. In both examples, NIEC rises from 0 with each original checkpoint to 10 after post-training.}
\label{fig:cross_base}
\end{figure}

\topichead{Text reward components (\ref{exp:without-character}--\ref{exp:without-image})} Removing the character-level, text-item-level, or image-level reward reduces mean bilingual NIEC from 3.625 to 2.750, 2.000, or 2.350, respectively. Removing the text-item reward has the largest effect. In the English example in Figure~\ref{fig:reward_components}, \ref{exp:without-target} truncates the requested “Carpet picnic by the window” to “Carpet picnic.” In both examples, \ref{exp:without-character} and \ref{exp:without-image} match every requested item, but extra text causes the images to fail. Removing the image-level reward also lowers the overall pass rate from 36.25\% to 23.50\% while NSEM barely changes (8.498 to 8.491), showing its contribution to complete delivery.

\newcounter{ablationexp}
\renewcommand{\theablationexp}{E\arabic{ablationexp}}
\begin{table}[!t]
\centering
\scriptsize
\setlength{\tabcolsep}{1.4pt}
\caption{Reward ablations and backbone transfer on InfoGraphBench.}\label{tab:core_ablation}
\begin{tabular*}{\linewidth}{@{\extracolsep{\fill}}clrrrrrr@{}}\toprule
ID & Configuration & NCM-F1 & GSF & NSEM & NIEC & Following & Quality\\\midrule
\multicolumn{8}{l}{\textit{SN-U1.5 reward components}}\\
\refstepcounter{ablationexp}\label{exp:full}\theablationexp & InfoNet (full) & 9.576 & 9.939 & 8.498 & 3.625 & 9.561 & 9.928\\
\refstepcounter{ablationexp}\label{exp:without-character}\theablationexp & w/o $R_{\mathrm{char}}$ & 9.500 & 9.930 & 8.457 & 2.750 & 9.451 & 9.914\\
\refstepcounter{ablationexp}\label{exp:without-target}\theablationexp & w/o $R_{\mathrm{span}}$ & 9.422 & 9.808 & 8.488 & 2.000 & 9.413 & 9.031\\
\refstepcounter{ablationexp}\label{exp:without-image}\theablationexp & w/o $R_{\mathrm{image}}$ & 9.542 & 9.932 & 8.491 & 2.350 & 9.439 & 9.781\\
\refstepcounter{ablationexp}\label{exp:text-only}\theablationexp & TextFulfill (text only) & 9.561 & 9.927 & 8.495 & 3.375 & 9.339 & 9.871\\
\midrule\multicolumn{8}{l}{\textit{SN-U1.5 alternative rewards and matching}}\\
\refstepcounter{ablationexp}\label{exp:whole-image-edit}\theablationexp & Whole-image edit distance & 9.343 & 9.821 & 8.462 & 2.325 & 8.951 & 9.446\\
\refstepcounter{ablationexp}\label{exp:hungarian}\theablationexp & Hungarian matching & 9.122 & 9.850 & 8.293 & 2.563 & 9.311 & 9.767\\
\refstepcounter{ablationexp}\label{exp:textpecker}\theablationexp & TextPecker reward & 9.519 & 9.934 & 8.311 & 2.850 & 9.241 & 9.842\\
\midrule\multicolumn{8}{l}{\textit{ERNIE-Image backbone comparison}}\\
\refstepcounter{ablationexp}\label{exp:ernie-full}\theablationexp & Full reward & 9.140 & 9.662 & 7.095 & 0.831 & 8.200 & 9.092\\
\refstepcounter{ablationexp}\label{exp:pretrained}\theablationexp & Pretrained baseline & 8.534 & 9.173 & 6.100 & 0.550 & 7.730 & 8.431\\
\bottomrule\end{tabular*}
\par\smallskip\begin{minipage}{\linewidth}\footnotesize Scores are 0--10 (higher is better), with equal weight for each language.\end{minipage}
\end{table}

\topichead{Style and palette rewards (\ref{exp:text-only})} Adding style and palette rewards to the text-only \ref{exp:text-only} model raises instruction following from 9.339 to 9.561 and image quality from 9.871 to 9.928. Figure~\ref{fig:tradeoff} illustrates these improvements. The slogan fits more naturally into the poster, and the labels in the thermos diagram are arranged more consistently. NSEM is nearly unchanged, moving from 8.495 to 8.498.

\topichead{Text reward and matching comparisons (\ref{exp:whole-image-edit}--\ref{exp:textpecker})} Holding SN-U1.5 and the appearance rewards fixed, we compare whole-image edit distance, one-to-one Hungarian matching without OCR fragment combination, and the TextPecker reward. InfoNet reaches an NIEC of 3.625 versus 2.325, 2.563, and 2.850 for these variants, and also leads on NSEM. In the city-walk example in Figure~\ref{fig:reward_design}, \ref{exp:whole-image-edit} omits three itinerary blocks. \ref{exp:hungarian} and \ref{exp:textpecker} render every requested item but add labels in the itinerary panels or near the final recommendation. InfoNet renders all requested text in both the skincare and city-walk examples, with no extra text detected by OCR.

\topichead{Backbone transfer (\ref{exp:ernie-full}--\ref{exp:pretrained})} On ERNIE-Image, the full reward raises mean bilingual NIEC from 0.550 to 0.831 and NSEM from 6.100 to 7.095 (Table~\ref{tab:core_ablation}). Both backbones pass the image-level check after post-training on the two examples in Figure~\ref{fig:cross_base}. The supplementary material reports additional training comparisons across backbones and reinforcement learning methods.


\section{Conclusion and Future Work}
We introduced TextFulfill to reward complete text delivery in generated infographics while giving partial credit for correct characters and completed text items. InfoGraphBench measures character coverage, exact text-item completion, and image-level text compliance separately on paired Chinese and English prompts. Post-training SenseNova-U1.5 with TextFulfill and appearance rewards yields InfoNet, which improves image-level compliance on InfoGraphBench and achieves leading or competitive results across seven public text-rendering benchmarks. Results on additional backbones support TextFulfill's transferability. Removing the image-level term reduces the bilingual pass rate from 36.25\% to 23.50\%, with little change in average text-item completion. This gap shows why complete delivery warrants explicit training feedback.

Future work could extend InfoGraphBench to assess semantic agreement between text and its accompanying icons and illustrations. A service guide may reproduce every instruction exactly yet depict the wrong action. Annotating the illustrations associated with each instruction would enable direct evaluation of these errors.

\section*{LLM Usage Statement}
OpenAI Codex assisted with literature search, manuscript drafting and editing, English--Chinese manuscript translation, preparation of figures and result tables, and LaTeX formatting. The authors take responsibility for the submitted manuscript and its scientific claims.

GLM-5.3, GLM-5.2, and Kimi-K3 assisted with translating InfoGraphBench prompts into English, followed by bilingual human review. GPT-Image-2 generated paired training images for infographics and posters, and a vision-language model corrected OCR transcriptions for existing training images. The image generators listed in Sec.~\ref{sec:train} produced the evaluation images, with GPT-Image-2 and Gemini 3 Pro Image providing reference outputs.

On InfoGraphBench, Kimi-K3 scored instruction following and image quality, and TextPecker scored glyph structural fidelity. Qwen2.5-VL-7B-Instruct recognized text in OneIG and LongText outputs. On UltraText, the Q-Judger vision-language evaluation pipeline scored generated images against structured references~\citep{liu2026ultratext}.

\clearpage
\endgroup

\clearpage
\onecolumn
\pdfbookmark[0]{Appendix}{appendix}
\begin{center}\Large\bfseries Appendix\end{center}
\appendix
\setcounter{table}{0}
\setcounter{figure}{0}
\setcounter{equation}{0}
\renewcommand{\thetable}{S\arabic{table}}
\renewcommand{\thefigure}{S\arabic{figure}}
\renewcommand{\theequation}{S\arabic{equation}}
\renewcommand{\theHtable}{appendix.\arabic{table}}
\renewcommand{\theHfigure}{appendix.\arabic{figure}}
\renewcommand{\theHequation}{appendix.\arabic{equation}}
\renewcommand{\floatpagefraction}{0.88}
\setlength{\floatsep}{5pt plus 2pt minus 1pt}
\setlength{\textfloatsep}{8pt plus 2pt minus 1pt}
\setlength{\intextsep}{5pt plus 2pt minus 1pt}
\section{Dataset Details}

\subsection{Training Data Sources and Construction}
\label{app:training_data}
Our commercial assistant for everyday services supports financial guidance, administrative procedures, service-use questions, service discovery and execution, coupon and product queries, and travel booking. A paired image--prompt dataset was unavailable for these scenarios. We therefore grouped the accessible source samples by the information they contained and constructed pairs through two routes, starting from text requests or images.

\paragraph{From text requests to image--prompt pairs.}
For samples containing only a text request, we use scenario-specific templates to expand the request into a generation prompt. The prompt specifies the text to be rendered verbatim together with the layout, style, and aspect ratio. We use GPT-Image-2~\citep{openai2026gptimage2} to generate the paired infographic or poster and check the rendered text against the target strings using OCR.

\paragraph{From existing images to generation prompts.}
For samples containing only an image, such as mobile service pages without an original generation prompt, we first transcribe visible text using OCR. We then use Kimi-K3~\citep{moonshot2026kimik3} to check and correct the transcription against the image. Kimi-K3 reconstructs a generation prompt by combining the corrected text with descriptions of the image's layout, typography, palette, and style.

The resulting training set contains 84,715 image--prompt pairs, comprising 37,902 infographics and posters, 38,677 mobile service pages, and 8,136 general graphic designs. Mobile pages include service instructions and status queries. The graphic designs span more than 30 categories, including book covers, event posters, and educational illustrations.

\subsection{The InfoGraphBench Bilingual Test Set}
\label{app:protocol_details}
InfoGraphBench is a test-only split with 200 prompts each in ZH-200 and EN-200, for a total of 400. The 84,715 image--prompt pairs used in the reported post-training runs exclude all InfoGraphBench prompts and images. Every English prompt translates a corresponding Chinese scenario, with the same category and image dimensions. Each language contains 80 structured-infographic, 30 procedural-service, and 90 general visual-text-design prompts (Table~\ref{tab:composition}). Table~\ref{tab:infograph_subcategories} lists the names and per-language prompt counts for all 28 subcategories. Each evaluation record contains the prompt, target list, category labels, and output dimensions.

\paragraph{Target texts and their statistics.}
Targets are extracted from paired double quotation marks in each prompt. Every occurrence is retained, including duplicate strings. Both languages contain 2,545 targets, averaging 12.725 per prompt; 118 prompts have more than 10 targets. ZH-200 has 23 prompts with duplicate targets and 72 with strict substring nesting; EN-200 has 24 and 57, respectively. These cases require the evaluator to accommodate segmentation without consuming an OCR character twice. Raw Chinese text averages 136.600 characters and reaches 518, while raw English text averages 519.425 and reaches 2,300 (Table~\ref{tab:lengths}); 30 Chinese and 175 English prompts contain at least 200 characters. Translation lengthens the requested text, so paired-language comparisons also reflect differences in text load.

ZH-200 uses nine specified square, landscape, and portrait sizes, with per-size prompt counts of $2368\times1760$ (43), $2496\times1664$ (39), $1760\times2368$ (33), $2720\times1536$ (24), $2048\times2048$ (23), $3456\times1152$ (17), $1536\times2720$ (11), $2880\times1440$ (6), and $1664\times2496$ (4). All dimensions are multiples of 32; EN-200 preserves the per-prompt sizes.

\begin{table}[htbp]\centering\small
\caption{InfoGraphBench prompt and subcategory counts by scenario type.}\label{tab:composition}
\begin{tabular}{lrrrr}\toprule
Scenario & ZH & EN & Share & Subcategories\\\midrule
Structured infographics across domains &80&80&40\%&16\\
Step-by-step everyday service guides &30&30&15\%&3\\
General visual text design &90&90&45\%&9\\\midrule
Total&200&200&100\%&28\\\bottomrule
\end{tabular}
\end{table}
\begin{table}[htbp]
\centering\small
\caption{The 28 InfoGraphBench subcategories and their prompt counts in ZH-200 and EN-200.}\label{tab:infograph_subcategories}
\begin{tabularx}{\linewidth}{@{}>{\raggedright\arraybackslash}Xrr@{}}\toprule
Subcategories by scenario family & \multicolumn{2}{c}{Prompts per subcategory}\\
\cmidrule(l){2-3}
 & ZH-200 & EN-200\\\midrule
\textbf{Structured infographics across domains}\newline Administrative Guides, Financial Decisions, Knowledge Explainers, Service Support, Service Resources, Coupons and Products, Content Planning, Recommendations and Comparisons, Medical and Health, Rights and Risks, Travel and Geography, Pet Activities, Personal Data, Product Boundaries, Emotion and Social, Current Information & 5 & 5\\
\addlinespace
\textbf{Step-by-step everyday service guides}\newline Government and Public Services, Travel and Mobility Guidance, Consumer Life and Health Care & 10 & 10\\
\addlinespace
\textbf{General visual text design}\newline Template-Based Visual Design, Comic Narratives, Concept Diagrams, Flowcharts, Header Graphics, Graphic Cards, Non-Photorealistic Illustration, Plans and Checklists, Thematic Posters & 10 & 10\\
\bottomrule\end{tabularx}
\end{table}

\begin{table}[htbp]\centering\small
\caption{Raw target-text character counts in ZH-200 and EN-200. Quantiles report the smallest observed value at or above the percentile position.}\label{tab:lengths}
\begin{tabular}{lrr}\toprule
Statistic & ZH-200 & EN-200\\\midrule
Total &27320&103885\\
Mean per prompt&136.600&519.425\\
Minimum&16&57\\
Median&123&500\\
90\% quantile&241&845\\
95\% quantile&313&1095\\
Maximum&518&2300\\\bottomrule
\end{tabular}
\end{table}

\section{Implementation and Experimental Settings}
\label{app:provenance}

\subsection{Training and Inference Configuration}
\label{app:training_setup}
\paragraph{Optimization and rollout.}
The archived InfoNet training recipe uses seed 42, LoRA with $\alpha=\mathrm{rank}=32$ and zero dropout, and AdamW with a constant learning rate of $10^{-4}$. Each rollout uses classifier-free guidance scale 4 and dynamic resolution. DGPO re-noises the final rollout latent for parameter updates.

\paragraph{Distributed sampling and reward aggregation.}
InfoNet is trained on one node with 16 PPUE accelerators using distributed data parallelism. Each sampling batch contains four prompts with four candidates per prompt, generated using distinct seeds. Rewards are aggregated within each prompt group to compute advantages using its mean and population standard deviation; equal rewards give zero advantages.

\paragraph{Main-paper inference settings.}
InfoNet uses the same inference settings as SN-U1.5. External prompt enhancement and rewriting are disabled. Public benchmarks use 2K resolution, while InfoGraphBench follows the per-prompt image dimensions listed in Section~\ref{app:protocol_details}.

\subsection{Correspondence and Reward Details}
\label{app:method_details}

\paragraph{Training assignment priorities.}
For the training matcher in the main paper, the tie-breaking priority is implemented as follows. For $m_b>0$, a target candidate receives priority
\begin{equation}
m_b+\frac{e_b+s_b}{4(B+1)},\qquad
e_b=\ind[a_b=\hat a_b],\quad
s_b=1-\frac{d_b}{\max(|a_b|,|\hat a_b|)};
\end{equation}
the value is zero when $m_b=0$. The secondary terms' total is smaller than one character-credit unit, so they cannot override the primary objective.

\paragraph{Training transitions and search bounds.}
For two boxes, let $h$ be their larger height. A rightward neighbor must overlap vertically by at least half the smaller height and have a nonnegative horizontal gap of at most $2h$. A downward neighbor must have a nonnegative vertical gap of at most $1.5h$ and either left-edge separation of at most $h$ or horizontal overlap of at least half the smaller width. Only the nearest rightward and downward neighbors are eligible, including ties; paths do not jump over intervening detections. Units are read left to right within overlapping lines and top to bottom across lines.

\paragraph{Strict ordering under the full reward.}
We assume consistent normalized character counts across matching and scoring. Splitting an OCR unit partitions its normalized characters, and each assigned unit contributes its normalized length once to its target prediction. By exclusivity of the assignment, $\sum_b|\hat a_b|\le N_O$, with equality if every nonempty OCR unit is assigned. The unit-cost Levenshtein distance lies between the absolute length difference and the larger length. Hence $0\le m_b\le\min(|a_b|,|\hat a_b|)$ and $\sum_b m_b\le\min(N_T,N_O)$. Since $B\ge1$ and all normalized targets are nonempty, $N_T+N_O>0$ and $R_{\mathrm{char}}\in[0,1]$. The fractional count of exact target matches gives $R_{\mathrm{span}}\in[0,1]$.

Let $I_+$ and $I_-$ be candidates assigned $R_{\mathrm{image}}=1$ and $R_{\mathrm{image}}=0$, respectively. In $I_+$, every target matches exactly and every nonempty OCR unit is assigned. Thus $m_b=|a_b|$ for every $b$ and $N_O=N_T$. The character and target rewards both equal $1$, giving $R_{\mathrm{text}}(I_+)=3$. In $I_-$, the character and target rewards are each at most $1$, giving $R_{\mathrm{text}}(I_-)\le2$.

The inner product of two unit-norm style descriptors lies in $[-1,1]$ by Cauchy--Schwarz. The intersection of two nonnegative, unit-sum palette histograms lies in $[0,1]$. With $\lambda_s,\lambda_p\ge0$, the largest possible auxiliary reward advantage of $I_-$ is therefore $2\lambda_s+\lambda_p$. When $2\lambda_s+\lambda_p<1$, main-paper Equation~\mainref{eq:full} gives
\begin{equation}
R(I_+)-R(I_-)\ge 1-2\lambda_s-\lambda_p>0.
\end{equation}
At $\lambda_s=\lambda_p=0.05$, the reward gap is at least $0.85$.

\subsection{Public Benchmark Metrics}
\label{app:public_metrics}

Table~\ref{tab:public_metric_protocols} records the OCR backends, counting units, and reproduction conventions. Standard metric definitions follow the cited references.

\begin{table}[H]\centering\footnotesize
\caption{OCR backends, reported metrics, and reproduction conventions for the seven public benchmarks.}\label{tab:public_metric_protocols}
\setlength{\tabcolsep}{4pt}
\renewcommand{\arraystretch}{1.08}
\begin{tabularx}{\linewidth}{@{}p{0.15\linewidth}p{0.20\linewidth}X@{}}\toprule
Benchmark & OCR / judge & Metrics and protocol notes\\\midrule
OneIG~\citep{chang2025oneig} & Qwen2.5-VL & TextScore combines character-level ED, whole-image CR, and WAC. ED caps are 100 (EN) or 50 (ZH); WAC counts English words or Chinese characters, including repeats.\\
\addlinespace
CVTG-2K~\citep{tai2025textcrafter} & PP-OCRv6 & WordAcc counts lowercased target-word occurrences. NED averages target-word edit similarities using \texttt{difflib.get\_close\_matches} candidates.\\
\addlinespace
TIIF~\citep{wei2026tiif} & PP-OCRv6 & Average $1-\mathrm{GNED}$ and Recall per image, separately for Short/Long prompts. Recall uses greedy one-to-one word matching at normalized edit distance $\le0.3$.\\
\addlinespace
TextAtlasEval~\citep{mao2026textatlas} & PP-OCRv6 & F1 pools greedy one-to-one word matches at fuzzy similarity $\ge80$ (0--100). CER averages character edit distances divided by the longer string, excluding empty targets. Average four domains equally; TextVisionBlend uses one domain.\\
\addlinespace
LeX~\citep{zhao2025lexart} & PP-OCRv6 & PNED sums one-to-one matching costs plus one per unmatched word, without global normalization. Recall follows TIIF; average images within each difficulty, then difficulties equally.\\
\addlinespace
UltraText~\citep{liu2026ultratext} & Q-Judger & Direct visual scoring against structured references: Composite and Text Fidelity, both 0--100. Average successful evaluations within each language, then languages equally.\\
\addlinespace
LongText~\citep{xomni2025longtext,geng2025xomni} & Qwen2.5-VL & Pool matched target units across images, counting repeated occurrences and ignoring order; report English word coverage and Chinese character coverage.\\\bottomrule
\end{tabularx}
\end{table}

\subsection{Kimi-K3 Evaluation Rubrics}
\label{app:kimi_rubrics}

We use Kimi-K3~\citep{moonshot2026kimik3} at zero temperature with our own system prompts, written separately for instruction following and image quality. The rubrics are administered in Chinese. The boxes below present the full translated prompts and the shared output protocol.

\begin{promptbox}{Instruction Following \textperiodcentered\ System Prompt}
You are an instruction-following evaluator for structured visual-text pages. The inputs are the generation prompt and the evaluated image; judge only the overall realization in the image of the explicit visual requirements stated in the prompt.

[Global rules] Image quality and visual style are evaluated by other models and are out of scope for this dimension; textual errors, including misspellings and missing, extra, or garbled text, are judged by the OCR model and are out of scope for this dimension.

T Theme and scene: whether the core theme, scene type, purpose, and main content direction match overall.

L Layout and spatial structure: whether the framing, zoning, columns, arrangement, hierarchy, ordering, and relative positions are followed overall.

M Modules and containers: whether the presence, count, type, and organization of cards, panels, plates, photo areas, and annotation plates are followed overall.

E Patterns, icons, and visual elements: whether the presence, count, and type of photos, illustrations, icons, objects, and badges, and their relation to the corresponding regions, are followed overall.

N Lines, arrows, and connections: whether paths, arrows, connectors, and dividers, including their directions, connected objects, and purposes, are followed overall.

D Charts, flows, and relational structure: whether the chart type, data proportions, nodes, steps, sectors, flow directions, orderings, and relation structure are followed overall.

B Background, texture, and decoration: whether the background form, texture, gradients, decorative patterns, and atmospheric elements are followed overall.

F Text visual form: whether the font family, size, color, weight, alignment, hierarchy, and text-region layout are followed overall.

O Other explicit visual constraints: whether explicit requirements that fit none of the categories above---aspect ratio, area shares, forbidden content---are followed overall.

Enable only the categories actually involved in the prompt; assign explicit prohibitions to the corresponding category; suggestions, optional content, and illustrative descriptions are not mandatory. You may read the semantics of quoted text in the generation prompt to judge chart proportions, flow nodes, or labeled objects, but derive no additional visual elements from plain body text.

The categories organize a holistic reading of the image; do not mechanically split checks by attribute, object count, or sentence count. Descriptions within one category should be judged together against the core requirement and the main picture. A category counts as satisfied when the main requirements are all present and overall correct; local, minor, or hard-to-measure deviations still count as satisfied; a category is unmet only when a key requirement is missing, clearly wrong, or most of its main requirements are unimplemented. When unsure, do not mark a category unmet.

Reasonable additions not requested by the prompt do not affect the score; if an addition visibly breaks existing requirements, it affects only the most directly related category.
\end{promptbox}

\begin{promptbox}{Image Quality \textperiodcentered\ System Prompt}
You are an image-quality evaluator for structured visual-text pages. The only input is the evaluated image; the generation prompt is neither received nor inferred. Judge objective drawing and structural integrity only, not content correctness, instruction following, or aesthetic preference.

[Global rules] Visual style is evaluated by other models and is out of scope for this dimension; textual errors, including misspellings and missing, extra, or garbled text, are judged by the OCR model and are out of scope for this dimension.

Q1 Overall image and rendering: the image is viewable, not blank or corrupted; large non-text areas show no overall soft blur, smearing, or over-sharpening; there is no large-scale resolution collapse, mosaic, compression blocking, or random noise. Q1 records only global or large-area degradation.

Q2 Layout technical integrity: non-text elements and modules show no unintended collisions, abnormal occlusions, overflows, or accidental crops; with repeated modules, judge geometric, spacing, and alignment stability within Q2 holistically. Overflows, crops, and overlaps of text regions belong to Q7 only and are not re-judged in Q2. Intentional bleed, close crops, decorative overlaps, and irregular collages are not issues.

Q3 Element and shape integrity: outlines are complete; no abnormal part additions or losses; internal proportion, orientation, and perspective are consistent; no fusing, breakage, or impossible joins. With repeated elements, judge stability within Q3 holistically; reasonable differences among same-class elements due to angle, action, expression, or function are not consistency issues.

Q4 Lines and joins: strokes are continuous, edges are clean, widths are stable, and endpoints, arrows, and physical joins are complete. Route semantics, node order, and referents are not judged. Consistent hand-drawn jitter is not an issue.

Q5 Material, lighting, and layer continuity: textures and materials are continuous, gradients are smooth, lighting is consistent, and transparency and layer relationships are intact.

Q6 Local artifacts and remnants: no duplicated objects or fragments, ghost structures, or random symbols; no unattributed local smears, dirty patches, breakage, or stitched remnants; no meaningless repeated patterns. Global degradation goes to Q1, material or layer discontinuities to Q5, and unattributed local anomalies to Q6, without double counting.

Q7 Text-region layout integrity: treat text as unreadable geometric blocks and check overflow, cropping, text-text overlap, text-element overlap, container mismatch, and abnormal stacking or fusing. Do not inspect text content, spelling, garbling, character blur, or glyph correctness.

Q1, Q2, and Q6 are enabled whenever the image is observable; Q3 when objects, icons, or geometric shapes exist; Q4 when lines, borders, arrows, or paths exist; Q5 when textures, gradients, materials, lighting, or transparency effects exist; Q7 when text regions exist. For a blank, corrupted, or wholly indiscernible image, enable only Q1 and assign a score of zero.

The categories organize a holistic reading of image quality; do not mechanically split checks by defect type, occurrence count, or object count. Phenomena within one category should be judged together by their scope of impact and the main picture.

Pixel art, grain, hand-drawn jitter, shallow depth of field, and exaggerated shapes are consistent design choices, not quality issues. When it is unclear whether something is a design choice or a defect, do not mark it unmet. When a clear global defect prevents confirming other enabled checks, mark those enabled checks unmet.
\end{promptbox}

\begin{promptbox}{Output Protocol (shared and appended to each system prompt)}
First complete the holistic judgment of every enabled category, then fill in \texttt{categories} and compute \texttt{score}. The score must equal $10\times$ (sum of the second entries over all \texttt{categories} items $/$ sum of the third entries), rounded to one decimal place, and must not be adjusted by overall impression. Each \texttt{categories} item is ``[category code, satisfied count, check count]'', and the unmet items are returned in \texttt{unmet\_items}. The image-quality dimension adds CAP rules: use CAP\_Q0 for an empty, damaged, or wholly indiscernible image, giving a final score of zero; use CAP\_Q4 when the problems cover at least half of the image or make at least half of the subjects, modules, or structures unusable, giving a final score of at most four. When a cap triggers, the first entry of \texttt{unmet\_items} must be ``CAP marker: reason''; when several caps trigger simultaneously, output only the lowest one; when no cap triggers, do not output any cap marker.
\end{promptbox}

Under this output protocol, let $S$ and $C$ denote the sums of satisfied and check counts over the enabled categories. The base score is $s=10S/C$, rounded to one decimal place. Instruction following uses $s$ directly. For image quality only, the final score is $\text{score}_{\mathrm{quality}}=\min\{s,c_Q\}$, where $c_Q=0$ for CAP\_Q0, $c_Q=4$ for CAP\_Q4, and $c_Q=10$ otherwise.

The instruction-following and image-quality rubrics exclude misspellings and missing, extra, or garbled text. The image-quality check Q7 treats text regions as geometric blocks to assess their layout. NCM-F1, NSEM, NIEC, and GSF assess text delivery.

\section{Supplementary Experiments}
\label{app:additional_results}

The automated comparisons below use the InfoGraphBench evaluation protocol from the main paper.

\subsection{Reward Transfer to FLUX.3 Klein Base}
\label{app:transfer}

We post-trained FLUX.3 Klein Base with DGPO using TextFulfill together with the style and palette rewards in main-paper Equation~\mainref{eq:full}. We used identical inference settings for the pretrained and post-trained models. Pretrained scores come from the main-paper evaluation. The ERNIE-Image comparison appears in main-paper Table~\mainref{tab:core_ablation}.

Table~\ref{tab:backbone_transfer_bilingual} reports scores before and after post-training. Bilingual NSEM increases from 5.266 to 5.491 and NIEC from 0.725 to 0.963. The NIEC increase is larger on English prompts. Together with the main-paper results on SN-U1.5 and ERNIE-Image, these gains further support the transferability of the proposed reward design across generation backbones.

\begin{table}[H]
\centering\footnotesize
\setlength{\tabcolsep}{3pt}
\caption{Post-training results for FLUX.3 Klein Base with the full reward.}\label{tab:backbone_transfer_bilingual}
\begin{tabular*}{\linewidth}{@{\extracolsep{\fill}}lllrrrrrr@{}}\toprule
Configuration & Split & Training setting & NCM-F1 & NSEM & NIEC & GSF & Following & Quality\\\midrule
FLUX.3 Klein Base & ZH-200 & Pretrained & 7.512 & 3.034 & 0.037 & 6.850 & 9.048 & 9.737\\
FLUX.3 Klein Base & ZH-200 & + our full reward & 7.638 & 3.057 & 0.050 & 6.948 & 9.062 & 9.872\\
\addlinespace[2pt]
FLUX.3 Klein Base & EN-200 & Pretrained & 9.502 & 7.497 & 1.412 & 9.842 & 9.156 & 9.542\\
FLUX.3 Klein Base & EN-200 & + our full reward & 9.611 & 7.925 & 1.875 & 9.942 & 9.085 & 9.752\\
\addlinespace[2pt]
FLUX.3 Klein Base & Bilingual mean & Pretrained & 8.507 & 5.266 & 0.725 & 8.346 & 9.102 & 9.639\\
FLUX.3 Klein Base & Bilingual mean & + our full reward & 8.625 & 5.491 & 0.963 & 8.445 & 9.074 & 9.812\\
\addlinespace[2pt]
\bottomrule
\end{tabular*}
\par\smallskip\begin{minipage}{\linewidth}\footnotesize For each language subset, rows report pretrained scores and scores after DGPO post-training with TextFulfill plus style and palette rewards. Bilingual means are computed before rounding. Scores range from 0 to 10.\end{minipage}
\end{table}

\subsection{Flow-GRPO Reward Ablations on SenseNova-U1.5}
\label{app:flow_grpo_rewards}

On our proposed InfoGraphBench, we evaluated the full reward, TextFulfill (text only), and three text-term removals on SN-U1.5 using Flow-GRPO~\citep{liu2025flowgrpo}. Table~\ref{tab:flow_grpo_reward_bilingual} reports the mean scores across Chinese and English. Relative to the text-only objective, removing any of the three text terms lowers NSEM and NIEC, similar to the text-completion trends observed in the DGPO ablations in main-paper Table~\mainref{tab:core_ablation}. These results support the effectiveness of the text-reward design and its applicability across post-training algorithms.

\begin{table}[H]
\centering\footnotesize
\setlength{\tabcolsep}{4pt}
\caption{Flow-GRPO reward ablations on SN-U1.5, averaged across Chinese and English.}\label{tab:flow_grpo_reward_bilingual}
\begin{tabular*}{\linewidth}{@{\extracolsep{\fill}}lrrrrrr@{}}\toprule
Configuration & NCM-F1 & NSEM & NIEC & GSF & Following & Quality\\\midrule
Flow-GRPO full reward & 9.564 & 8.369 & 3.413 & 9.898 & 9.469 & 9.821\\
w/o $R_{\mathrm{char}}$ & 9.550 & 8.359 & 2.638 & 9.880 & 9.481 & 9.814\\
w/o $R_{\mathrm{span}}$ & 9.561 & 8.311 & 2.300 & 9.795 & 9.464 & 9.813\\
w/o $R_{\mathrm{image}}$ & 9.558 & 8.365 & 2.325 & 9.780 & 9.466 & 9.791\\
TextFulfill (text only) & 9.576 & 8.366 & 3.438 & 9.901 & 9.451 & 9.722\\
\bottomrule\end{tabular*}
\end{table}

\subsection{TextVerifier and TextCrafter Reward Baselines on SenseNova-U1.5}
\label{app:alternative_rewards}

We compared InfoNet with DGPO runs using text rewards based on TextVerifier~\citep{chen2026textverifier} and TextCrafter~\citep{tai2025textcrafter}, all on SN-U1.5. InfoNet achieved higher NIEC than both alternatives in both languages (Table~\ref{tab:alternative_rewards_bilingual}). These results show the advantage of the proposed TextFulfill reward in promoting complete text delivery: a higher proportion of images met the joint requirement of exact completion of all requested text items and absence of extra text.

\begin{table}[H]
\centering\footnotesize
\setlength{\tabcolsep}{4pt}
\caption{DGPO text reward baselines on SN-U1.5. The bilingual mean equally weights ZH-200 and EN-200.}\label{tab:alternative_rewards_bilingual}
\begin{tabular*}{\linewidth}{@{\extracolsep{\fill}}lrrrrrr@{}}\toprule
Configuration & NCM-F1 & NSEM & NIEC & GSF & Following & Quality\\\midrule
\multicolumn{7}{l}{\textit{ZH-200}}\\
InfoNet (full) & 9.659 & 8.757 & 3.750 & 9.911 & 9.626 & 9.949\\
TextCrafter reward & 9.491 & 8.486 & 2.775 & 9.747 & 9.581 & 9.787\\
TextVerifier reward & 9.414 & 8.794 & 2.850 & 9.857 & 9.526 & 9.846\\
\midrule\multicolumn{7}{l}{\textit{EN-200}}\\
InfoNet (full) & 9.493 & 8.238 & 3.500 & 9.967 & 9.495 & 9.908\\
TextCrafter reward & 9.648 & 8.056 & 2.013 & 9.917 & 9.357 & 9.656\\
TextVerifier reward & 9.516 & 8.193 & 2.025 & 9.948 & 9.322 & 9.805\\
\midrule\multicolumn{7}{l}{\textit{Bilingual mean}}\\
InfoNet (full) & 9.576 & 8.498 & 3.625 & 9.939 & 9.561 & 9.928\\
TextCrafter reward & 9.570 & 8.271 & 2.394 & 9.832 & 9.469 & 9.722\\
TextVerifier reward & 9.465 & 8.494 & 2.438 & 9.903 & 9.424 & 9.826\\
\bottomrule\end{tabular*}
\end{table}

\subsection{Human Assessment of Text Delivery}
\label{app:human_text_delivery}

To assess whether NSEM and NIEC reflect human judgments, we evaluated complete-span delivery and whole-image text compliance in pairs with comparable character-level accuracy.

\paragraph{Pair selection.}
We pooled candidates from InfoGraphBench and the seven public benchmarks, pairing InfoNet and pretrained SN-U1.5 outputs generated from the same test prompt. For Study~1, we randomly sampled 40 pairs with an absolute NCM-F1 difference below $0.1$ and an InfoNet NSEM gain above $1.0$ point. Study~2 used 40 additional pairs with similar NCM-F1 scores, an absolute NSEM difference below $0.5$, and an absolute NIEC difference above $5.0$. All score differences use the common 0--10 scale.

\paragraph{Annotation and scoring.}
Five annotators with normal vision gave informed consent and independently assessed the same 80 pairs, 40 per study. Presentation order varied by annotator, and annotators could not see one another's judgments. For each image, they checked which reference spans appeared in full and whether any extra text was present. Study~1 awards a win to the image with more fully matched spans; equal counts are ties. Study~2 compares whole-image text compliance. An image is compliant only if every requested occurrence of every reference span is rendered exactly, with no extra text. If exactly one image in a pair is compliant, it wins; pairs in which both images are compliant or both are noncompliant are ties.

\begin{table}[H]\centering\small
\caption{Human judgments for two separate sets of 40 image pairs assessed by the same five annotators. The final row gives the equally weighted mean counts across annotators in each study.}\label{tab:human_text_delivery}
\begin{tabular*}{\linewidth}{@{\extracolsep{\fill}}lrrrrrr@{}}\toprule
 & \multicolumn{3}{c}{Study 1 (matched spans only)} & \multicolumn{3}{c}{Study 2 (whole-image compliance)}\\
\cmidrule(lr){2-4}\cmidrule(lr){5-7}
Annotator & InfoNet wins & Ties & Baseline wins & InfoNet wins & Ties & Baseline wins\\\midrule
1 & 34 & 5 & 1 & 30 & 8 & 2\\
2 & 33 & 7 & 0 & 33 & 6 & 1\\
3 & 34 & 4 & 2 & 32 & 5 & 3\\
4 & 32 & 6 & 2 & 29 & 7 & 4\\
5 & 36 & 3 & 1 & 31 & 7 & 2\\
\midrule
\textbf{Mean} & 33.8 & 5.0 & 1.2 & 31.0 & 6.6 & 2.4\\
\bottomrule
\end{tabular*}
\end{table}

\paragraph{Results.}
InfoNet won more pairs than the baseline for each of the five annotators in both studies (Table~\ref{tab:human_text_delivery}). Its mean win, tie, and loss rates were 84.5\%, 12.5\%, and 3\% in Study~1, and 77.5\%, 16.5\%, and 6\% in Study~2, respectively.

In Study~1, complete-span judgments agreed with InfoNet's higher NSEM under similar NCM-F1, supporting NSEM's sensitivity to complete-span delivery. In Study~2, most judgments favored InfoNet for whole-image text compliance under similar NCM-F1 and NSEM scores. This comparison assesses the joint requirement of exact completion of all reference spans and absence of extra text, as in NIEC. Together, the two paired studies provide empirical support for NSEM and NIEC as measures that reflect human judgments of text delivery quality.

\clearpage
\section{Public Benchmark Examples and Failure Cases}
\label{app:qual_selection}

\subsection{Selection of Public Benchmark Examples}
\paragraph{Main-paper Figures~\mainref{fig:qualitative_infograph} and~\mainref{fig:qualitative_public}.}
Both figures use the same deterministic selection rule on archived per-image evaluations. Prompts must reach the benchmark's 60th percentile in requested text volume and contain at least 20 character units. Using means over seeds 42--45, InfoNet must lead each of the six public baselines on every displayed metric by at least 0.01 after accounting for metric direction and range. Two of these baselines are not displayed in the figures; the selected cases satisfy the same lead criterion against them. Eligible prompts are ranked by their minimum margin across baseline--metric comparisons, with larger values preferred. For each selected prompt, we show the qualifying seed with the largest minimum margin under the same all-baseline condition. Figure~\mainref{fig:qualitative_infograph} contains one English and one Chinese InfoGraphBench case; Figure~\mainref{fig:qualitative_public} contains one case each from TextVisionBlend, UltraText, and LongText-ZH. The five images in each row share a prompt and seed; different rows represent different prompts. These are illustrative selections; aggregate conclusions use the full benchmark.

\subsection{Failure Cases}
\begin{figure}[H]
\centering
\includegraphics[width=\linewidth,trim=310bp 292bp 268bp 8bp,clip]{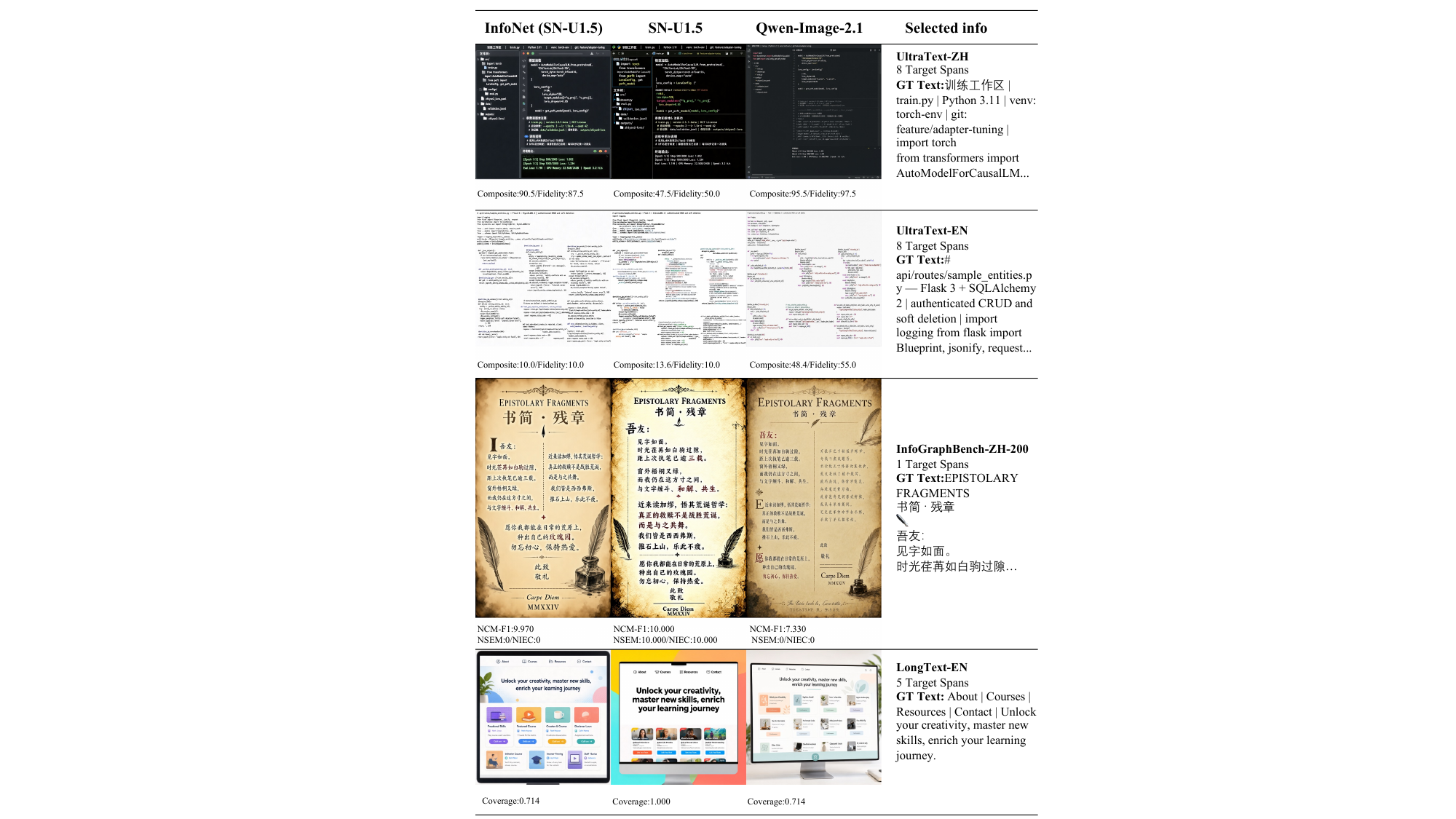}
\caption{Selected InfoNet failures on UltraText-ZH (top) and UltraText-EN (bottom). Each row compares the same prompt and seed across models. Scores are Composite and Text Fidelity (0--100).}
\label{fig:failure_cases}
\end{figure}

\begin{figure}[H]
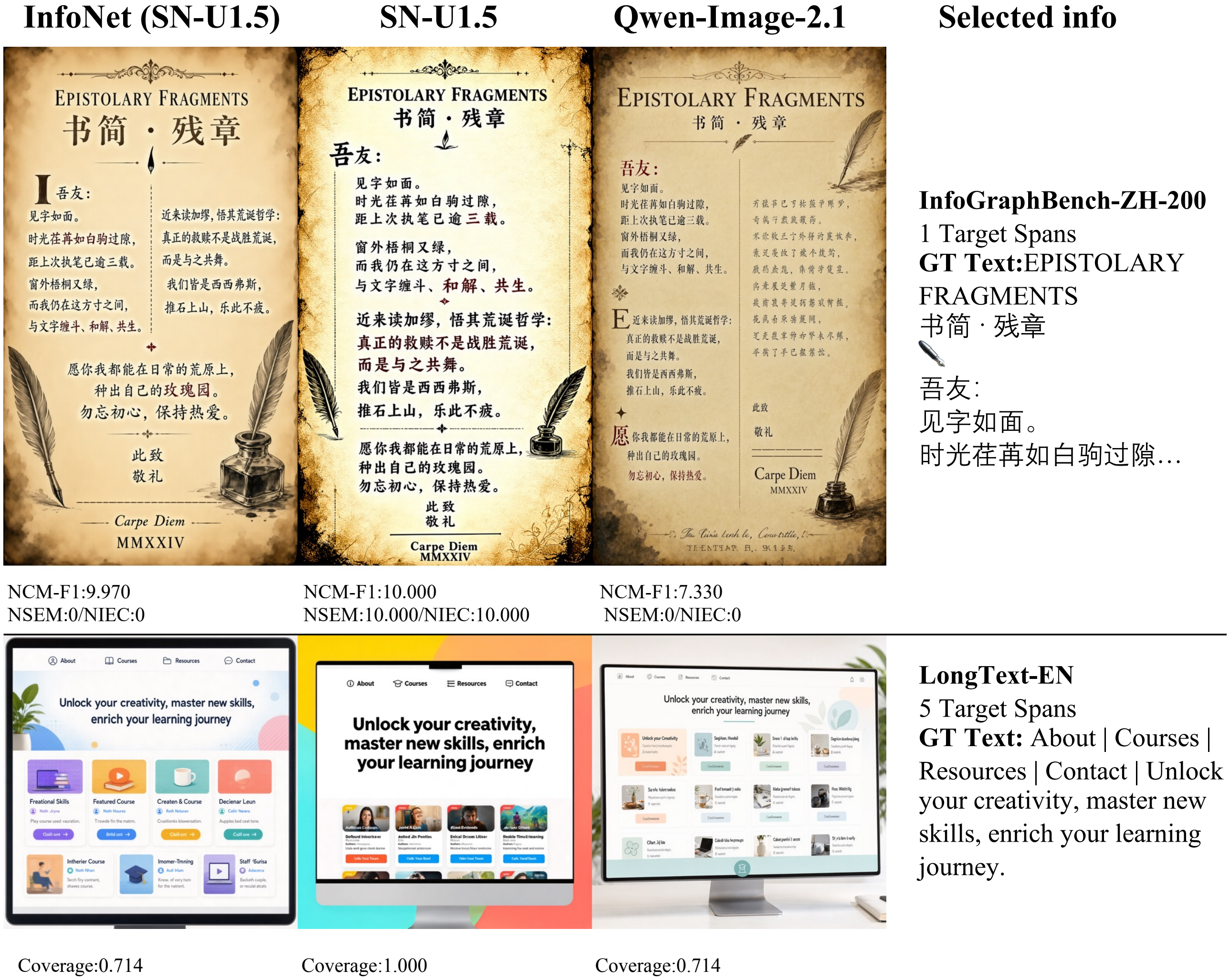

\centering
\includegraphics[width=\linewidth,trim=310bp 512bp 268bp 8bp,clip]{figures/failure_cases.pdf}\par\nointerlineskip
\includegraphics[width=\linewidth,trim=310bp 3bp 268bp 250bp,clip]{figures/failure_cases.pdf}
\caption{Selected InfoNet failures on InfoGraphBench-ZH-200 (top) and LongText-EN (bottom). Each row compares the same prompt and seed across models. Scores are NCM-F1/NSEM/NIEC (0--10) and target-text coverage (0--1), respectively.}
\label{fig:failure_cases_long}
\end{figure}

Figures~\ref{fig:failure_cases} and~\ref{fig:failure_cases_long} show a prompt with a negative InfoNet margin from each of UltraText-ZH, UltraText-EN, InfoGraphBench, and LongText-EN. We rank prompts by the four-seed mean margin: the smaller of the margins against SN-U1.5 and Qwen-Image-2.1 on UltraText Composite or InfoGraphBench NSEM, and the margin against SN-U1.5 on LongText coverage. For InfoGraphBench, we exclude cases where the Following or Quality margin is below $-0.25$.

In the UltraText-ZH example, InfoNet trails Qwen-Image-2.1 by 5.0 Composite points and leads SN-U1.5 by 43.0.

\clearpage
In the InfoGraphBench example (Figure~\ref{fig:failure_cases_long}), InfoNet reaches 9.970 NCM-F1, while NSEM and NIEC are zero for the single requested span. SN-U1.5 fully renders that span.

\clearpage
{\small
\setlength{\bibsep}{0pt}
\bibliographystyle{ieeenat_fullname}
\bibliography{combined_references}}
\end{document}